\documentclass[letterpaper]{article}
\PassOptionsToPackage{numbers,sort&compress}{natbib}
\usepackage[preprint]{neurips_2026}

\pdftrailerid{}

\usepackage[T1]{fontenc}

\usepackage{microtype}
\usepackage{amsmath,amssymb}
\usepackage{graphicx}
\usepackage[dvipsnames]{xcolor}
\usepackage{xspace}
\usepackage{booktabs}
\usepackage[hyphens]{url}
\usepackage[font=small,labelfont=bf,labelsep=period]{caption}
\usepackage{enumitem}
\usepackage{placeins}
\usepackage{tikz}
\usetikzlibrary{arrows.meta}
\usepackage{algorithm}
\usepackage{algpseudocode}
\usepackage{colortbl}

\definecolor{linkblue}{rgb}{0.21,0.49,0.74}
\usepackage[breaklinks,colorlinks,allcolors=linkblue]{hyperref}
\hypersetup{pdfcreator={},pdfproducer={}}

\makeatletter
\providecommand{\theHALG@line}{}
\renewcommand{\theHALG@line}{\thealgorithm.\arabic{ALG@line}}
\makeatother

\newcommand{\MyPara}[1]{\noindent\textbf{\textit{#1}}~}
\newcommand{\figref}[1]{Figure~\ref{#1}}
\newcommand{\secref}[1]{Section~\ref{#1}}
\definecolor{oursbg}{RGB}{226,236,252}
\definecolor{refgray}{RGB}{110,110,110}
\definecolor{gain}{RGB}{0,128,60}
\definecolor{loss}{RGB}{200,40,40}
\newcommand{\refval}[1]{\textcolor{refgray}{#1}}
\newcommand{\better}[1]{{\scriptsize\textcolor{gain}{\,#1}}}
\newcommand{\worse}[1]{{\scriptsize\textcolor{loss}{\,#1}}}
\newcommand{\sys}{GUI-Geass\xspace}

\AddToHook{cmd/appendix/after}{\suppressfloats[t]}

\title{\sys: Reducing the Cost of GUI Agents\\via Region-of-Interest Observation}
\author{Zhenxu Zhu\textsuperscript{1,*}
  \quad
  Jiecheng Jiang\textsuperscript{1,*}
  \quad
  Yanwen Xia\textsuperscript{2,\textdagger}\\[0.5em]
  {\small \textsuperscript{1}National University of Singapore}\\
  {\small \textsuperscript{2}AutoRatio Lab}\\[0.5em]
  {\footnotesize\normalfont \textsuperscript{*}Equal contribution.
  \quad \textsuperscript{\textdagger}Corresponding author.}\\[0.3em]
  {\small\normalfont Correspondence: contact@autoratio.org}
}
\date{}

\begin{document}
\maketitle
\suppressfloats[t]
\begin{abstract}
GUI agents are expensive to run: a major overhead comes from the screenshots, which the model needs to understand the task state and decide the next action.
Some methods reduce this overhead by retraining the model or pruning tokens inside it, but they need access to the model's internals and are difficult to apply to closed models.
We take a different approach: reducing visual tokens from the agent's perspective. Our key insight is that each model call needs high-resolution detail in only a small part of the screen, such as the area that shows whether the last action worked. We propose \sys, an observation harness that plugs in before each model call. It never touches the model, so it works with open and closed models. \sys gives each model call a low-resolution view of the whole screen and one or more high-resolution crops of regions of interest (ROIs). The challenge is to keep the ROI small and cheap to select, yet sufficient for the call. To address this, a small learned selector reads the task and selects the ROI by the job of each call. For example, it can select one ROI to check the last action and another to decide the next action.
When the ROI is inaccurate, the view can still show a rough picture of what it misses.
We evaluate \sys on OSWorld-Verified and WebArena-Verified. On average, it reduces tokens by 40\% and task cost by 39\%, while lowering the success rate by only 1.1 points compared with full-resolution screenshots.
\end{abstract}
\section{Introduction}
\label{sec:intro}

\begin{figure}[t]
\centering
\resizebox{\linewidth}{!}{\input{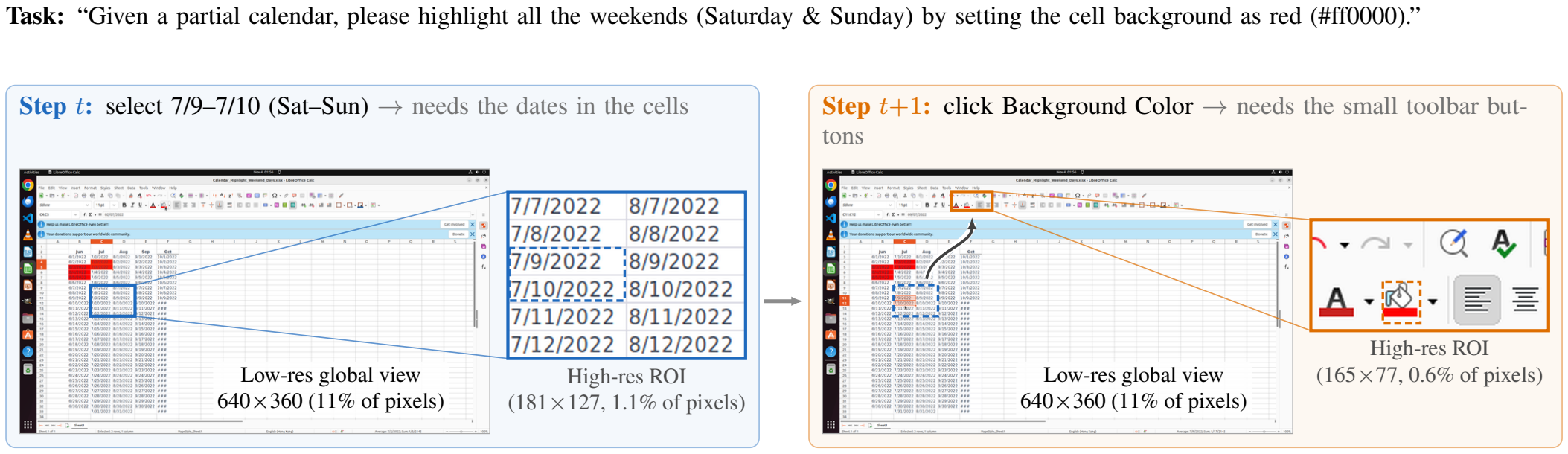}}
\caption{\textbf{Each step needs high resolution in only a small region, and this region moves as the task progresses.} The example is an OSWorld task in LibreOffice Calc; screenshots come from our evaluation runs, and ROIs are marked by hand. At step $t$, the agent selects the next weekend and must read the dates in the cells. At step $t{+}1$, it clicks Background Color and must tell this small button from its drop-down arrow. A 640$\times$360 view of the whole screen plus a high-resolution crop of the ROI sends about 12\% of the pixels of a 1920$\times$1080 screenshot.}
\label{fig:teaser}
\end{figure}

GUI agents operate computers much as people do: they look at the screen and then click, type, or scroll. At each step, a vision-language model (VLM) typically receives a screenshot, which it needs to understand the task state and decide the next action~\cite{osworld,uitars,osworld2}. In this way, agents browse the web, send emails, and edit spreadsheets and documents on a user's behalf. They have drawn strong interest from both academia and industry, including Anthropic's computer use~\cite{anthropic2024computeruse}, OpenAI's Operator~\cite{openai2025cua}, and computer use in OpenAI's Codex~\cite{openai2026codex}. However, GUI agents are expensive to run, and a major overhead comes from the screenshots~\cite{screenshotsortools}. A single 1920$\times$1080 screenshot costs about 2.7K visual tokens for Claude Fable 5~\cite{anthropicvision}. Agents that keep earlier screenshots in their context pay for them again at every later step~\cite{revision}. In our measurement, screenshots make up about 79\% of the input tokens (\secref{sec:prelim}).

Some methods reduce this overhead by retraining the model or pruning tokens inside it~\cite{showui,aquaui,revision}, but they need access to the model's internals and are difficult to apply to closed models. Other methods crop or zoom into the screen, but only to locate a single target (known as GUI grounding)~\cite{regionfocus,iris,fastfocus}. We take a different approach: reducing visual tokens from the agent's perspective. Our key insight is that each model call needs high-resolution detail in only a small part of the screen, such as the area that shows whether the last action worked. We call this part the \emph{region of interest} (ROI) of the call. Human vision works in the same way: the eye sees sharply only in a small central area and only roughly around it, which is known as foveated vision~\cite{strasburger2011peripheral,rosenholtz2016peripheral,curcio1990photoreceptor}. Graphics and video systems have long used this idea to save computation and bandwidth~\cite{guenter2012foveated,geisler1998foveated}. \figref{fig:teaser} shows an example: at each step, the ROI is only a small part of the screen.

We propose \sys, an observation harness that plugs in before each model call. It never touches the model, so it works with open and closed models. Inspired by foveated vision, \sys gives each model call a high-resolution crop of its ROI and a low-resolution view of the whole screen. The challenge is to keep the ROI small and cheap to select, yet sufficient for the call to do its job.

It is difficult to meet all three requirements at once: small, sufficient, and cheap to select. An ROI that is too large erases the savings. An ROI that is too small may miss essential details and cause mistakes or extra steps. The ROI also changes as the task proceeds: in \figref{fig:teaser}, it moves from the cells to a toolbar button. So the ROI has to be selected frequently to adapt to the task state, and each selection has its own cost. This makes it difficult to keep the selection cheap.

\sys addresses this challenge in three ways. First, to keep the ROI small and sufficient, \sys proposes \emph{job-specific ROIs}: selecting the ROI by the job of each call and by the task. For example, one ROI shows where the last action took effect, and another shows the content that the task asks for next. We report the size of these ROIs in \secref{sec:experiments:overall} and their effect in \secref{sec:experiments:ablation}. Second, to keep the selection cheap, \sys reduces the cost of each selection with its own ROI selector, instead of using the agent's main model. The selector has two alternative versions. The rule-based version is model-free. The learned version is a small model that is trained to select the ROI. Third, as a remedy for an inaccurate ROI, \sys uses the view to show a rough picture of what the ROI misses. We discuss why following screen changes alone is not enough in \secref{sec:method:overview}.

We implement \sys on two popular GUI agent frameworks, Agent S3~\cite{agents3} and the agent loop of UI-TARS~\cite{uitars}, and evaluate it on two representative benchmarks, OSWorld-Verified~\cite{osworld,osworldverified} and WebArena-Verified~\cite{webarena,hattami2025webarena}. We evaluate recent models, including GPT-6 Luna, Claude Haiku 5.5, and GPT-6 Astra. Compared with full-resolution screenshots, \sys reduces tokens by 40\% and task cost by 39\% on average, while lowering the success rate by only 1.1 points.

In summary, we make the following contributions:
\begin{itemize}[leftmargin=1.5em]
  \item We show that screenshots are a major overhead of GUI agents, and that each model call needs high-resolution detail in only a small part of the screen (\secref{sec:prelim}).
  \item We propose \sys, an observation harness for open and closed models, which gives each model call a high-resolution crop of a job-specific ROI and a low-resolution view of the whole screen (\secref{sec:method}).
  \item We evaluate \sys thoroughly and show that its design is cost-efficient (\secref{sec:experiments}).
\end{itemize}

\FloatBarrier

\section{Related Work}
\label{sec:related}

\MyPara{GUI agents.}\label{sec:related:agents}
GUI agents complete tasks by operating graphical user interfaces on desktops~\cite{agents3,opencua}, mobile devices~\cite{mobileagentv2}, and the web~\cite{focusagent,prune4web}. Agents can observe the screen as text, such as an accessibility tree~\cite{osworld}, but such text is often noisy, incomplete, or long~\cite{uground,osworldhuman}. Screenshots work with almost any application and remain the main observation of recent agents~\cite{uitars,osworld2}. Agents also differ in how they organize the model calls of a step. Some split reflection, which checks whether the last action worked, and action selection into separate calls~\cite{agents3,mobileagentv2}, while others integrate them into one call~\cite{uitars,opencua}. \sys supports both: it plugs in before each call and selects one ROI for each job of the call.

\MyPara{Visual token reduction.}
Many methods lower the cost of GUI agents by reducing the visual tokens of each screenshot inside the model. ShowUI~\cite{showui} identifies redundant screen patches and skips them in the attention layers of the model it trains, and ReVision~\cite{revision} drops patches that repeat across consecutive screenshots and retrains the model. GUIPruner~\cite{guipruner} prunes tokens without training but keeps interactive elements, and other methods merge or prune tokens in similar ways~\cite{aquaui,stpgui,trace}. Because these methods operate inside the model, they cannot be applied to closed models served through APIs. \sys instead reduces the image before it reaches the model, so it applies to any VLM, including closed models.

\MyPara{GUI grounding.}
GUI grounding locates the screen element that an instruction refers to, such as the Save button for ``click the Save button''. GUI-Actor~\cite{guiactor} proposes candidate regions with an attention-based head instead of generating coordinates as text; we adapt it as an ROI baseline. Targets are small on high-resolution screens~\cite{screenspotpro}, so many methods zoom into or crop the relevant region before predicting the location~\cite{regionfocus,iris,dimogui,guilens,fastfocus,rankground}. These methods crop to locate a target that an instruction or a first prediction already points to. \sys instead crops before the model call has decided anything: its ROI shows what the call needs to check the last action or choose the next one, and its goal is to cut tokens, not to locate a target.

\MyPara{Foveated vision.}\label{sec:related:foveated}
The human eye sees sharply only in the fovea, a small central area, and less sharply toward the periphery~\cite{strasburger2011peripheral}. Outside GUIs, several VLM methods pair a low-resolution view with high-resolution crops~\cite{ps3,awares,foveater,gazevlm}, and others zoom into the image for the details that a question needs~\cite{vstar,vicrop,cropvlm}. These methods target one question about one image, and most of them need access to the model. \sys applies foveated vision to the model calls of a GUI agent: the low-resolution view serves as the periphery, and the ROI crop serves as the fovea.

\FloatBarrier

\section{Preliminary Analysis}
\label{sec:prelim}

We observe three facts about GUI agents. All numbers are for Agent S3 with GPT-6 Luna on OSWorld-Verified.

\MyPara{Screenshots are the cost to cut.} When the agent receives full-resolution screenshots, they make up about 79\% of the tokens that it uses for reflection and action selection. We estimate that they make up about 76\% of the cost of these calls (Appendix~\ref{app:screenshot-cost}).

\MyPara{A lower resolution alone is not enough.} A simple way to cut these tokens is to send every screenshot at a low resolution (Low-res in Table~\ref{tab:main-results}). Low-res uses 60\% fewer tokens, but the success rate falls from 62.3\% to 51.9\%.

\begin{figure}[!htbp]
  \centering
  \definecolor{PrelimBlue}{RGB}{31,106,190}
  \begin{tikzpicture}[x=\columnwidth,y=\columnwidth,font=\scriptsize,
      image/.style={inner sep=0pt,outer sep=0pt,anchor=north west}]
    \draw[rounded corners=3pt,draw=PrelimBlue!45,fill=PrelimBlue!5,line width=0.4pt]
      (0,0) rectangle (1,-0.44);
    \node[anchor=north west,inner sep=0pt] at (0.025,-0.021)
      {\textbf{Task:} Capitalize the first letter of every word.};
    \node[image] (full) at (0.025,-0.079)
      {\includegraphics[width=0.56\columnwidth]{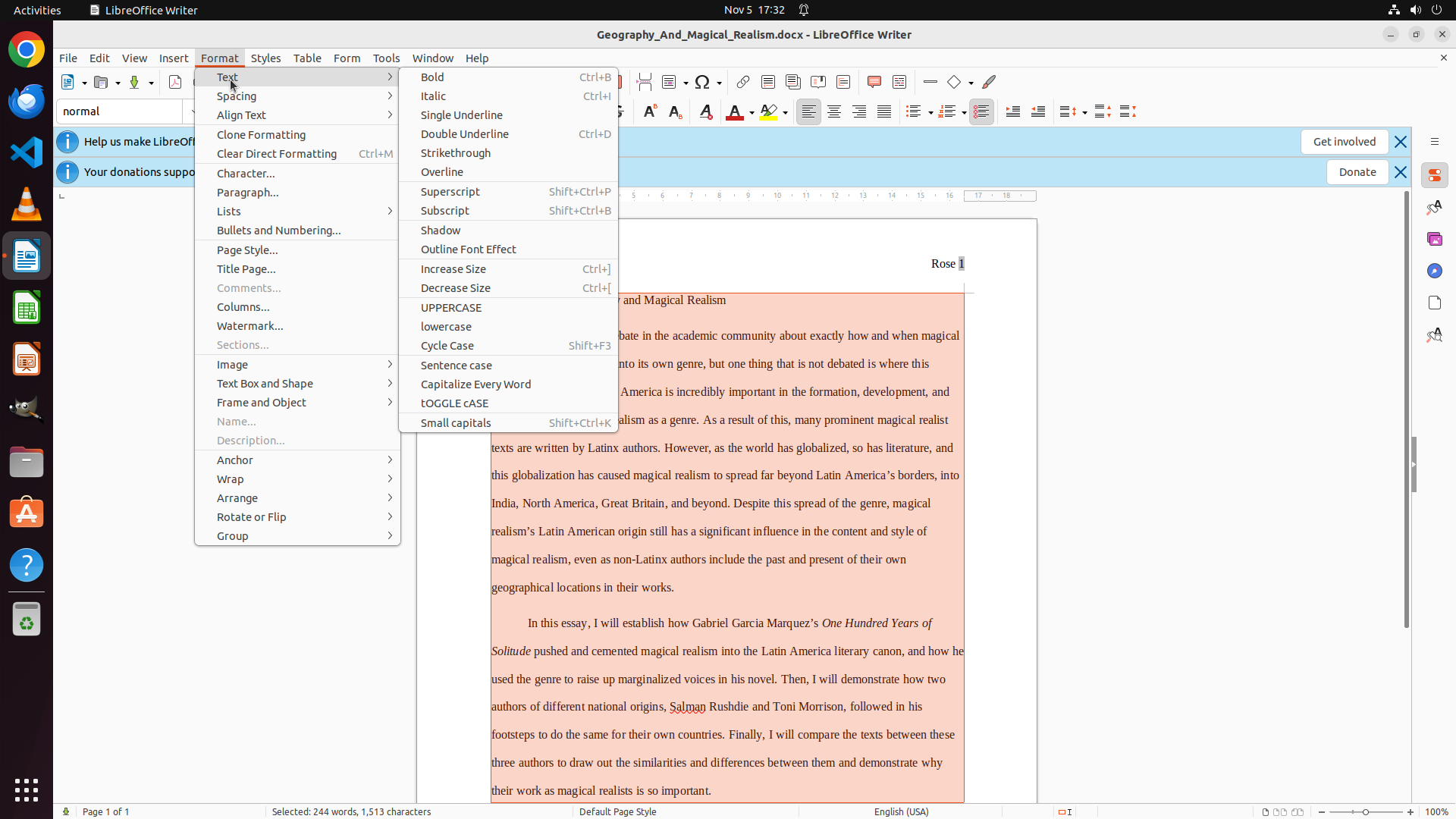}};
    \draw[black!35,line width=0.3pt] (full.south west) rectangle (full.north east);
    \begin{scope}[shift={(full.north west)},x=0.000291667\columnwidth,y=-0.000291667\columnwidth]
      \draw[PrelimBlue,line width=0.8pt] (525,390) rectangle (816,571);
      \coordinate (detailtop) at (816,390);
      \coordinate (detailbottom) at (816,571);
    \end{scope}
    \node[image] (detail) at (0.635,-0.115)
      {\includegraphics[trim=525bp 509bp 1104bp 390bp,clip,width=0.34\columnwidth]{figures/prelim/writer-full.png}};
    \draw[PrelimBlue,line width=0.8pt] (detail.south west) rectangle (detail.north east);
    \draw[PrelimBlue!70,line width=0.4pt] (detailtop) -- (detail.north west)
      (detailbottom) -- (detail.south west);
    \begin{scope}[shift={(detail.north west)},x=0.00116838\columnwidth,y=-0.00116838\columnwidth]
      \draw[PrelimBlue,line width=0.55pt,densely dashed] (22,105) rectangle (182,127);
    \end{scope}
    \node[anchor=north,inner sep=0pt,text=black!70] at ([yshift=-2pt]full.south)
      {Full-resolution screenshot};
    \node[anchor=north,inner sep=0pt,text=black!70] at ([yshift=-2pt]detail.south)
      {Text submenu detail};
  \end{tikzpicture}
  \caption{A decision from a full-screenshot run of Agent S3. The inset enlarges the case options in the Text submenu, with a dashed box around the command the agent chose.}
  \label{fig:prelim-writer}
\end{figure}

\MyPara{Each step needs high resolution in only a small region.} In Figure~\ref{fig:prelim-writer}, the agent must read the case options in the Text submenu to select its next action. The box around these options covers about 2.5\% of the screen. Figure~\ref{fig:teaser} shows two more examples. Over the steps that we label for training (Section~\ref{sec:method:training}), the median ROI covers 3.5\% of the screen.

These three facts motivate \sys (Section~\ref{sec:method}). \sys sends a low-resolution view of the whole screen and a high-resolution crop of the small region that each model call needs.

\FloatBarrier

\section{Method}
\label{sec:method}

We introduce \sys, an observation harness that aims to reduce the token consumption of GUI agent tasks. For each model call, the ROI Selector selects an ROI (Section~\ref{sec:method:selector}). The Observation Builder then sends a high-resolution crop of the ROI and a low-resolution view of the whole screen (Section~\ref{sec:method:builder}). We also briefly describe how we train the learned selector (Section~\ref{sec:method:training}).

\subsection{Problem Formulation}
\label{sec:method:formulation}
At step $t$, a GUI agent is given the task $g$, the screenshot $I_t$, and the history $H_t$ of earlier actions and screenshots. It makes one or more model calls and outputs the next action $a_t$. Each call has a job $j$, such as reflection or action selection. A call can also have several jobs (Section~\ref{sec:method:builder}). \sys replaces $I_t$ in the call for job $j$ with the observation \begin{equation} O_t^j = \{D(I_t),\, C(I_t, b_t^j)\}. \label{eq:obs} \end{equation} Here, $D(I_t)$ is a low-resolution view of the whole screen. $C(I_t, b_t^j)$ crops the box $b_t^j$ from $I_t$ at its original resolution. We call $b_t^j$ the ROI of job $j$. An empty ROI sends the view alone. Our goal is to choose ROIs that reduce token consumption while each call still sees the details its job needs.

\subsection{Overview}
\label{sec:method:overview}
\begin{figure}[!htbp]
\centering
\resizebox{\linewidth}{!}{\input{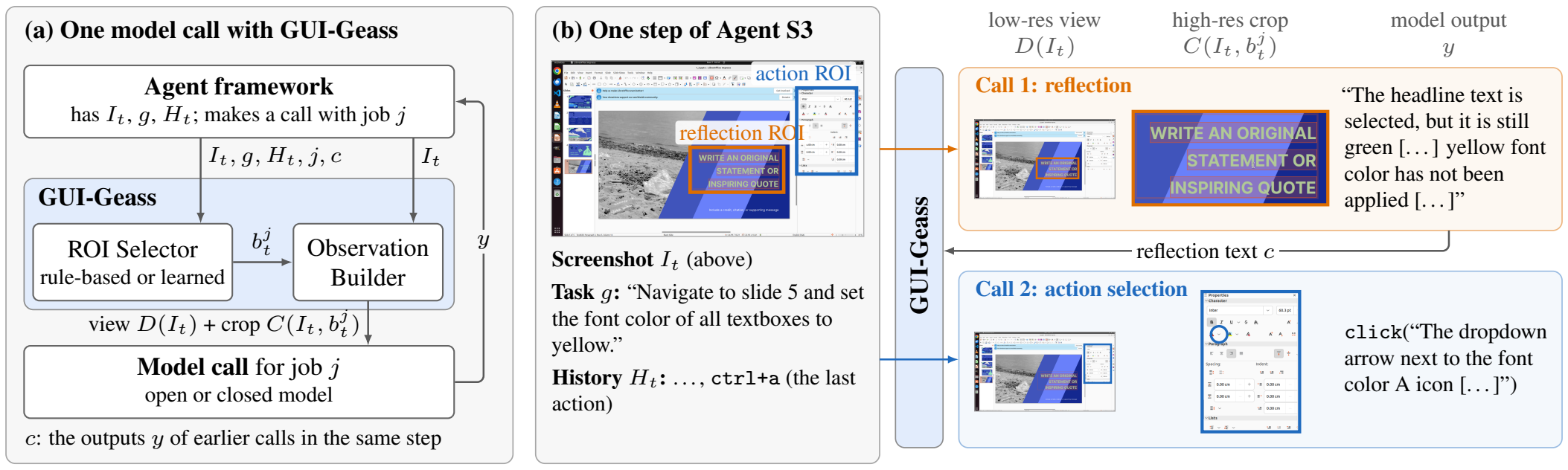}}
\caption{\textbf{Overview of \sys.} (a) The procedure for a model call with a single job: the ROI Selector selects an ROI, and the Observation Builder builds a low-resolution view and a high-resolution crop, which the model receives in place of the screenshot. Section~\ref{sec:method:builder} covers calls with multiple jobs. (b) One step of Agent S3~\cite{agents3} from our evaluation. \sys runs once for each of its two calls, and the two images of a call have about 20\% of the pixels of the full screenshot. The circle marks the next click.}
\label{fig:method}
\end{figure}

At a high level, \sys plugs into an agent framework. It sits between the framework and its model calls. The framework still runs the loop. For each model call, \sys replaces the screenshot with an observation (Equation~\ref{eq:obs}). \sys has two modules. The ROI Selector takes the screenshot, the task, and the history, and it outputs the ROI of the call (Section~\ref{sec:method:selector}). The Observation Builder takes the screenshot and the ROI, and it outputs the observation (Section~\ref{sec:method:builder}). Figure~\ref{fig:method}(a) shows the two modules for one model call. Figure~\ref{fig:method}(b) shows one step of Agent S3~\cite{agents3}, which makes two calls.

\sys follows three key principles. \textbf{(1) Look back to check, look ahead to act.} Each job, such as reflection or action selection, gets its own ROI. Reflection checks the last action, so it looks back at where that action took effect. Action selection prepares the next action, so it looks ahead to where that action will take place. \textbf{(2) Select by the task, not only by screen changes.} A simple selector crops where the screen changed. But the next action sometimes needs a part of the screen that did not change, such as a button that was there all along. So the selector should read the task and the history to decide where to look. \textbf{(3) Keep the whole screen in sight.} An ROI can be inaccurate. As a remedy, every call also gets a low-resolution view of the whole screen, which shows what lies outside the ROI. The ROI Selector implements principles~1 and~2 (Section~\ref{sec:method:selector}), and the Observation Builder implements principle~3 (Section~\ref{sec:method:builder}).

Algorithm~\ref{alg:step} gives the details of one step. The ROI Selector is also given $c$, the outputs of all earlier calls in the same step. For example, some agents reflect on the last action before they select the next action (Section~\ref{sec:related:agents}). For such an agent, $c$ holds the reflection text when the ROI for action selection is selected.

\providecommand{\geassline}[1]{{\setlength{\fboxsep}{1.5pt}\hspace*{-\fboxsep}\colorbox{oursbg}{#1}}}
\begin{algorithm}[!htbp]
\caption{One step $t$ of an agent with \sys. \mbox{\textsc{Select}} is the ROI Selector, and \mbox{\textsc{Build}} is the Observation Builder. $y$ stands for the output of a call. $c$ stands for the outputs of all earlier calls in the same step. Shaded lines are added by \sys.}
\label{alg:step}
\algtext*{EndFor}
\begin{algorithmic}[1]
\Require task $g$, screenshot $I_t$, history $H_t$
\State $c \gets \emptyset$
\For{each model call of the step, with job $j$}
\State \geassline{$b_t^j \gets \textsc{Select}(I_t, g, H_t, j, c)$}
\State \geassline{$O_t^j \gets \textsc{Build}(I_t, b_t^j)$}
\State $y \gets \textsc{Call}_j(O_t^j, g, H_t, c)$ \Comment{the agent's own call}
\State $c \gets c \cup \{y\}$
\EndFor
\State Execute the action and update the history to $H_{t+1}$
\end{algorithmic}
\end{algorithm}

\sys attaches to the agent framework at two points. The ROI Selector runs before a model call. The Observation Builder runs right before the call is sent to the model. \sys also adds a note to the system prompt of each call that it handles. The note explains how to read the view, the crop, and their labels (Section~\ref{sec:method:builder}). The framework keeps its loop, its actions, and its model. \sys never touches the model, so it works with closed API models.

\FloatBarrier
\subsection{ROI Selector}
\label{sec:method:selector}
The ROI Selector selects one ROI for each job of a model call (\textsc{Select} in Algorithm~\ref{alg:step}). An ROI is one box on the screen, or it is empty. Let $y(O) = \textsc{Call}_j(O, g, H_t, c)$ be the output of a call that is given the observation $O$. The target of the selector is the smallest box that leaves this output unchanged: \begin{equation} b_t^{j\star} = \arg\min_{b}\; |b| \quad \text{s.t.} \quad y\big(\textsc{Build}(I_t, b)\big) = y(I_t), \label{eq:target} \end{equation} where $|b|$ is the area of $b$. We do not compute this target; it is an ideal. The rest of this section describes the two versions of the selector and relates them to the principles of Section~\ref{sec:method:overview}.

\MyPara{Rule-based selector.} The rule-based selector is the simple version of the ROI Selector. It needs no model and no training. It compares the screenshot with the previous one and finds the regions where the pixels changed. It uses these changes to position a single crop and adjusts its size toward a target fraction of the screen. If nothing changed, it keeps the location of the previous crop. The changed pixels are where the last action took effect, so this selector looks back (principle~1). The next action often continues near the last one, so reflection and action selection share this crop. The crop comes with the view of the whole screen (principle~3). Because the selector does not consider the task, its crop may omit unchanged regions that are relevant to the next action. The learned selector fills this gap.

\MyPara{Learned selector.} The learned selector is a small vision-language model that runs locally (Section~\ref{sec:method:training}). It reads a low-resolution copy of the screenshot and returns one box, or no box. It runs with a question that fits the job (principle~1). We train the learned selector for different jobs, with one question for each job. In our evaluation, the jobs are reflection and action selection. We leave other jobs for future work. For reflection, it selects the region that shows the outcome of the last action. For action selection, it selects the region that supports the next action. We call the results \emph{job-specific ROIs}. In Figure~\ref{fig:method}, the last action selected the headline text on the slide, and the next action clicks the font color control on the right. The reflection ROI covers the headline, and the action ROI covers the control. Besides the screenshot, the selector reads the task and the past actions, and for action selection also the reflection text (principle~2). It can therefore select a region that did not change. The view gives the model information about areas outside the crop (principle~3). For the next call, the selector chooses a new ROI based on the current screenshot and the job of that call.

\MyPara{Corner cases.} Three cases get no crop. At the first step, no action has been taken yet, and the call gets the full screenshot. When no single region fits, the selector returns no box, and the call gets the view alone. When the output of the selector is invalid, it is sent back once with the reason; if it is still invalid, the call gets the view alone (Algorithm~\ref{alg:select} in Appendix~\ref{app:method}). A valid output is either an empty list or a single box with positive width and height that lies within the screen and covers at most a fraction $\alpha$ of its area. We set $\alpha = 0.65$ in our experiments.

\subsection{Observation Builder}
\label{sec:method:builder}
The Observation Builder builds the observation of Equation~\ref{eq:obs} from the screenshot and the ROI. The view $D(I_t)$ is the screenshot scaled down to a fixed size. It keeps the whole screen in sight (principle~3). Its scale factor $z$ is the width of the screen divided by the width of the view. In our setting, a 1920$\times$1080 screen with a 640$\times$360 view has $z = 3$. The crop $C(I_t, b_t^j)$ is cut from the screenshot at its original resolution. The selector gives the box $b_t^j$ as fractions $(x_1, y_1, x_2, y_2)$ of the screen. On a screen of $W \times H$ pixels, the crop spans from $(x_0, y_0) = (\lfloor x_1 W \rfloor, \lfloor y_1 H \rfloor)$ to $(\lceil x_2 W \rceil, \lceil y_2 H \rceil)$, so rounding never cuts the selected region. The model must relate the images to the screen, so one text line comes before each image. The line states whether the image is the view or a crop, its box on the screen, and how its pixels map to the screen. A pixel $(u, v)$ of the crop maps to the screen position \begin{equation} (x,\, y) = (x_0 + u,\; y_0 + v). \label{eq:map} \end{equation} A pixel of the view maps to $(zu,\, zv)$. A short note in the system prompt explains this layout to the model. Earlier screenshots in the history keep the form in which they were first sent. Appendix~\ref{app:method} gives the rule for small screens, where a crop does not pay off.

\MyPara{Calls with several jobs.} In some agent frameworks, one model call does several jobs. For example, UI-TARS~\cite{uitars} makes a single call per step. This call checks the last action and selects the next one. For such a call, the ROI Selector selects one ROI for each job, and the Observation Builder adds one crop for each ROI. The ROIs of two jobs can cover nearly the same region. To avoid sending the same pixels twice, the Observation Builder merges such ROIs. It measures how much two ROIs $b$ and $b'$ overlap by their intersection over union (IoU): \begin{equation} \mathrm{IoU}(b, b') = \frac{|b \cap b'|}{|b| + |b'| - |b \cap b'|}, \label{eq:iou} \end{equation} where $|b|$ is the area of $b$, and $|b \cap b'|$ is the area that both boxes cover. If the IoU is at least 0.8, the Observation Builder sends a single crop of the smallest box that covers both ROIs.

\subsection{Training the Learned Selector}
\label{sec:method:training}
The learned selector needs an ROI label for each model call. Public GUI datasets do not have such labels. We build them from AgentNet~\cite{opencua}, a public set of human demonstrations. We keep only tasks that AgentNet marks as completed and of good quality, and we remove every task whose instruction is close to an OSWorld task. We then take one step per task. For each step, GPT-6.1 Sol labels the ROI of each job. It is given the recorded next action only for the action ROI. A second pass then keeps, revises, or rejects each label. We split the labeled steps by task into a training set and a set for model selection. For training, we widen each label so that it also covers the regions that GPT-6.1 Sol and an earlier selector select without the recorded action. A training label is therefore a sufficient region, not a minimal one. We also add steps from the training tasks, such as the state after a wrong action or the end of a task, and label them separately (Appendix~\ref{app:method}). We check a random sample of 200 labels by hand, and 96.5\% of them are correct.

We fine-tune Qwen3-VL-4B~\cite{qwen3vl} with LoRA~\cite{lora} to predict the label from the inputs of the selector. The label model uses the recorded action, but the selector is never given it. With the action as an input, the selector could simply draw a box around the recorded click, and at run time the agent has not chosen its action yet. Appendix~\ref{app:method} gives the label prompts, the data sizes, the training settings, and the accuracy on held-out steps. We will release the selector with our code.

\FloatBarrier

\section{Experiments}
\label{sec:experiments}

We evaluate \sys with multiple models on OSWorld-Verified~\cite{osworld,osworldverified} and WebArena-Verified~\cite{webarena,hattami2025webarena}.

\subsection{Experimental Setup}
\label{sec:experiments:setup}

Our evaluation covers 361 desktop tasks from OSWorld-Verified and 250 web tasks from WebArena-Verified. From OSWorld-Verified, we exclude eight Google Drive tasks that require account setup. From WebArena-Verified, we sample 50 tasks at random from each of five sites. On both benchmarks, our main comparisons use GPT-6 Luna and Claude Haiku 5.5 for reflection and action selection, both with medium reasoning effort. Appendix~\ref{app:protocol} describes the evaluation protocol. On both benchmarks, each task run is limited to 50 action steps and 30 minutes of execution time. On OSWorld-Verified, a run is also limited to 100 API requests.

In Table~\ref{tab:main-results}, we report task success rate (SR), the mean number of action steps per task, and the mean number of tokens per task. We also report the mean area of nonempty ROI crops as a percentage of the original screenshot. SR is the percentage of tasks that pass the benchmark's official evaluation. The token count covers input and output for reflection and action selection, including ROI selection when the base model performs it. In Table~\ref{tab:cost-models}, we report grounding tokens separately and estimate API costs using provider list prices and recorded cache usage. Token totals include the main model, grounding, and local ROI selection. Cost totals include the API costs of the main model and grounding, plus the estimated cost of running the selector. For \sys with GPT-6 Luna on OSWorld-Verified, the standard deviation over the three runs is 2.3 points. Appendix~\ref{app:protocol} describes how we select and aggregate task runs.

In our main experiments, we use Agent S3~\cite{agents3} as the agent framework. For these comparisons, we average the success rate over three runs per configuration. We compare \sys, which uses the learned selector, with five baselines that vary the screen observations used for reflection and action selection. \textbf{Full screenshot} uses the full-resolution screenshot, and \textbf{Low-res} uses a low-resolution view of the whole screen. The three ROI baselines pair this view with a high-resolution crop when one is available. \textbf{Rule ROI} is our rule-based method introduced in Section~\ref{sec:method:selector}. It positions the crop based on changes between consecutive screenshots, with a target size of 25\% of the screen (``mid'' in Table~\ref{tab:main-results}). \textbf{GUI-Actor ROI} uses the compact 2B variant of GUI-Actor~\cite{guiactor}, whose grounding head directly proposes regions that can be used as high-resolution crops. \textbf{Base-model ROI} makes an additional call to the same model to select a crop shared by reflection and action selection. Across all evaluations, we use GPT-6 Luna with medium reasoning effort for grounding on full-resolution screenshots because it has higher reported accuracy on ScreenSpot-Pro~\cite{screenspotpro,inkling2small,uitars157b} than UI-TARS-1.5-7B, the grounding model used in Agent S3~\cite{agents3}. We exclude in-model token reduction methods~\cite{showui,aquaui,revision} because they require access to model internals, which the closed APIs we evaluate do not provide.

\subsection{Overall Results}
\label{sec:experiments:overall}

Across both benchmarks and both models, \sys stays within three percentage points of Full screenshot in task success rate (1.1 points lower on average) while using 31--47\% fewer tokens (40\% on average; Table~\ref{tab:main-results}). It also achieves a higher success rate than each of the other four baselines.

\begin{table}[!htbp]
\centering
\caption{\textbf{Results on two benchmarks.} We evaluate 361 tasks on OSWorld-Verified and 250 on WebArena-Verified. SR is the task success rate. Steps and tokens (in thousands) are means per task. Crop is the mean area of nonempty ROI crops as a percentage of the original screenshot, using the same attempts as steps and tokens. Tokens cover reflection and action selection, and ROI selection only when the base model performs it (Base-model ROI); grounding is excluded. Small numbers give the change relative to the full screenshot, in points for SR and in percent otherwise; green is better and red is worse. Changes use unrounded means. Bold marks the best value among the methods other than the reference.}
\label{tab:main-results}
\small
\setlength{\tabcolsep}{3.5pt}
\newcommand{\srresult}[2]{#1\hspace{0.5em}\makebox[2em][l]{#2}}
\resizebox{\linewidth}{!}{\begin{tabular}{lrrrrrrrr}
\toprule
 & \multicolumn{4}{c}{OSWorld-Verified} & \multicolumn{4}{c}{WebArena-Verified} \\
\cmidrule(lr){2-5}\cmidrule(lr){6-9}
Method & SR (\%)$\uparrow$ & Steps$\downarrow$ & Tokens (k)$\downarrow$ & Crop (\%) & SR (\%)$\uparrow$ & Steps$\downarrow$ & Tokens (k)$\downarrow$ & Crop (\%) \\
\midrule
\multicolumn{9}{l}{\textit{GPT-6 Luna}} \\
\hspace{0.6em}\refval{Full screenshot (reference)} & \srresult{\refval{62.3}}{} & \srresult{\refval{12.2}}{} & \srresult{\refval{318.1}}{} & -- & \srresult{\refval{48.5}}{} & \srresult{\refval{11.4}}{} & \srresult{\refval{347.0}}{} & -- \\
\hspace{0.6em}Low-res & \srresult{51.9}{\worse{$-$10.4}} & \srresult{12.6}{\worse{$+$3\%}} & \srresult{\textbf{127.1}}{\better{$-$60\%}} & -- & \srresult{36.9}{\worse{$-$11.6}} & \srresult{11.6}{\worse{$+$1\%}} & \srresult{\textbf{143.3}}{\better{$-$59\%}} & -- \\
\hspace{0.6em}Rule ROI (mid) & \srresult{59.3}{\worse{$-$3.0}} & \srresult{11.7}{\better{$-$4\%}} & \srresult{188.1}{\better{$-$41\%}} & 25.6 & \srresult{38.4}{\worse{$-$10.1}} & \srresult{10.6}{\better{$-$7\%}} & \srresult{196.6}{\better{$-$43\%}} & 26.9 \\
\hspace{0.6em}GUI-Actor ROI & \srresult{56.6}{\worse{$-$5.7}} & \srresult{11.6}{\better{$-$5\%}} & \srresult{148.1}{\better{$-$53\%}} & 11.4 & \srresult{40.5}{\worse{$-$8.0}} & \srresult{11.2}{\better{$-$2\%}} & \srresult{151.1}{\better{$-$56\%}} & 3.1 \\
\hspace{0.6em}Base-model ROI & \srresult{56.1}{\worse{$-$6.2}} & \srresult{\textbf{10.7}}{\better{$-$12\%}} & \srresult{173.7}{\better{$-$45\%}} & 20.3 & \srresult{42.7}{\worse{$-$5.9}} & \srresult{\textbf{9.8}}{\better{$-$14\%}} & \srresult{194.7}{\better{$-$44\%}} & 21.2 \\
\rowcolor{oursbg}\hspace{0.6em}\textbf{Ours} & \srresult{\textbf{61.2}}{\worse{$-$1.1}} & \srresult{12.3}{\worse{$+$1\%}} & \srresult{173.3}{\better{$-$46\%}} & 19.1 & \srresult{\textbf{45.7}}{\worse{$-$2.8}} & \srresult{10.7}{\better{$-$6\%}} & \srresult{184.8}{\better{$-$47\%}} & 20.6 \\
\midrule
\multicolumn{9}{l}{\textit{Claude Haiku 5.5}} \\
\hspace{0.6em}\refval{Full screenshot (reference)} & \srresult{\refval{69.3}}{} & \srresult{\refval{13.7}}{} & \srresult{\refval{496.8}}{} & -- & \srresult{\refval{51.1}}{} & \srresult{\refval{9.1}}{} & \srresult{\refval{318.8}}{} & -- \\
\hspace{0.6em}Low-res & \srresult{63.8}{\worse{$-$5.5}} & \srresult{14.5}{\worse{$+$6\%}} & \srresult{273.4}{\better{$-$45\%}} & -- & \srresult{43.6}{\worse{$-$7.5}} & \srresult{10.5}{\worse{$+$15\%}} & \srresult{\textbf{187.6}}{\better{$-$41\%}} & -- \\
\hspace{0.6em}Rule ROI & \srresult{66.3}{\worse{$-$3.0}} & \srresult{14.0}{\worse{$+$2\%}} & \srresult{357.8}{\better{$-$28\%}} & 26.2 & \srresult{47.5}{\worse{$-$3.6}} & \srresult{10.0}{\worse{$+$10\%}} & \srresult{248.3}{\better{$-$22\%}} & 27.1 \\
\hspace{0.6em}GUI-Actor ROI & \srresult{64.6}{\worse{$-$4.7}} & \srresult{13.7}{\worse{$+$0.4\%}} & \srresult{297.1}{\better{$-$40\%}} & 11.8 & \srresult{45.5}{\worse{$-$5.6}} & \srresult{10.1}{\worse{$+$11\%}} & \srresult{194.4}{\better{$-$39\%}} & 3.1 \\
\hspace{0.6em}Base-model ROI & \srresult{62.3}{\worse{$-$7.0}} & \srresult{\textbf{11.3}}{\better{$-$17\%}} & \srresult{\textbf{250.8}}{\better{$-$50\%}} & 13.0 & \srresult{47.5}{\worse{$-$3.6}} & \srresult{\textbf{8.7}}{\better{$-$4\%}} & \srresult{216.8}{\better{$-$32\%}} & 14.5 \\
\rowcolor{oursbg}\hspace{0.6em}\textbf{Ours} & \srresult{\textbf{68.1}}{\worse{$-$1.3}} & \srresult{13.6}{\better{$-$0.4\%}} & \srresult{317.8}{\better{$-$36\%}} & 18.8 & \srresult{\textbf{52.0}}{\better{$+$0.9}} & \srresult{9.5}{\worse{$+$5\%}} & \srresult{220.6}{\better{$-$31\%}} & 21.0 \\
\bottomrule
\end{tabular}}
\end{table}

By pairing the low-resolution view with high-resolution crops, \sys achieves a success rate 4.2--9.3 percentage points higher than Low-res across the four settings. This improvement suggests that high-resolution crops provide additional task-relevant visual details that help the agent complete more tasks. We also test Mid-res (1072$\times$603), one whole-screen image that costs as many tokens per screenshot as \sys. Its success rate is above Low-res and below \sys (Appendix~\ref{app:extensions}), which suggests that good crops can perform better than a clearer whole-screen image.

Among the methods that use high-resolution crops, \sys achieves the highest task success rate in all four settings in Table~\ref{tab:main-results}. It improves on Rule ROI by 1.8--7.3 percentage points and on GUI-Actor ROI by 3.4--6.5 percentage points.

In Table~\ref{tab:main-results}, Full screenshot does not have the lowest mean step count. These averages combine successful and unsuccessful runs, so we also compare how many steps each method needs to successfully complete the same tasks. Among tasks that all six methods solve with GPT-6 Luna, Full screenshot takes the fewest steps on average on both benchmarks (Appendix~\ref{app:extensions}, Table~\ref{tab:app-matched-steps}). When a task remains incomplete, the agent using Full screenshot sometimes notices and takes additional steps, while agents using other methods sometimes miss this and return \texttt{DONE} prematurely.

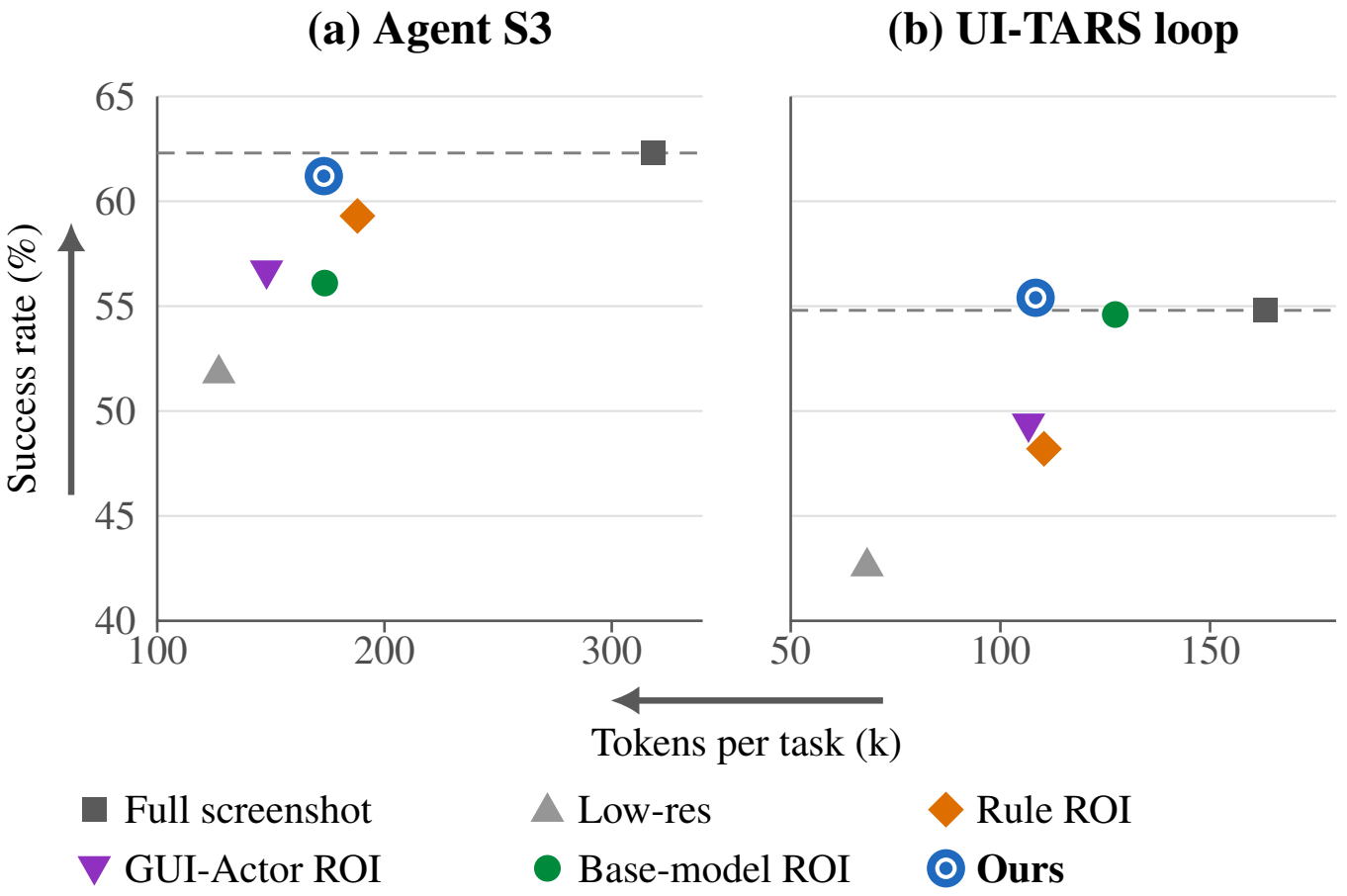
\begin{figure}[!htbp]
\centering
\resizebox{0.72\linewidth}{!}{
\definecolor{FwFull}{RGB}{90,90,90}
\definecolor{FwLow}{RGB}{150,150,150}
\definecolor{FwRule}{RGB}{222,110,0}
\definecolor{FwActor}{RGB}{144,48,192}
\definecolor{FwBase}{RGB}{0,138,60}
\definecolor{FwOurs}{RGB}{31,106,190}
\newcommand{\FwSq}[2]{\fill[#1] ([shift={(-2.1pt,-2.1pt)}]#2) rectangle ++(4.2pt,4.2pt);}
\newcommand{\FwTri}[2]{\fill[#1] ([yshift=3pt]#2) -- ([shift={(2.9pt,-2.1pt)}]#2) -- ([shift={(-2.9pt,-2.1pt)}]#2) -- cycle;}
\newcommand{\FwDia}[2]{\fill[#1] ([yshift=3.1pt]#2) -- ([xshift=3.1pt]#2) -- ([yshift=-3.1pt]#2) -- ([xshift=-3.1pt]#2) -- cycle;}
\newcommand{\FwInv}[2]{\fill[#1] ([yshift=-3pt]#2) -- ([shift={(2.9pt,2.1pt)}]#2) -- ([shift={(-2.9pt,2.1pt)}]#2) -- cycle;}
\newcommand{\FwCirc}[2]{\fill[#1] (#2) circle[radius=2.3pt];}
\newcommand{\FwOursMark}[1]{\fill[FwOurs] (#1) circle[radius=3.3pt]; \draw[white, line width=0.7pt] (#1) circle[radius=1.5pt];}
\begin{tikzpicture}[x=1in, y=1in, font=\fontsize{7}{8.4}\selectfont,
    axis/.style={black!65, line width=0.45pt},
    grid/.style={black!13, line width=0.35pt},
    fullref/.style={black!50, line width=0.5pt, densely dashed},
    tick/.style={inner sep=1.5pt, text=black!70},
    ptitle/.style={font=\fontsize{8}{9.6}\selectfont\bfseries, inner sep=0pt, anchor=south}]

  \foreach \offset/\title in {0.37/{(a) Agent S3},1.88/{(b) UI-TARS loop}} {
    \begin{scope}[shift={(\offset,0.62)}]
      \node[ptitle] at (0.65,1.35) {\title};
      \foreach \v in {40,45,50,55,60,65} {
        \pgfmathsetmacro{\level}{(\v-40)*0.05}
        \draw[grid] (0,\level) -- (1.30,\level);
        \ifdim\offset pt<1pt
          \node[tick, anchor=east, xshift=-2pt] at (0,\level) {\v};
        \fi
      }
      \draw[axis] (0,1.25) -- (0,0) -- (1.30,0);
    \end{scope}
  }

  \begin{scope}[shift={(0.37,0.62)}, x=0.00541667in, y=0.05in]
    \foreach \v in {100,200,300} {
      \draw[axis] (\v-100,0) -- ++(0,-2pt);
      \node[tick, anchor=north, yshift=-1pt] at (\v-100,0) {\v};
    }
    \draw[fullref] (0,62.3-40) -- (240,62.3-40);
    \FwSq{FwFull}{318.1-100,62.3-40}
    \FwTri{FwLow}{127.1-100,51.9-40}
    \FwDia{FwRule}{188.1-100,59.3-40}
    \FwInv{FwActor}{148.1-100,56.6-40}
    \FwCirc{FwBase}{173.7-100,56.1-40}
    \FwOursMark{173.3-100,61.2-40}
  \end{scope}

  \begin{scope}[shift={(1.88,0.62)}, x=0.01in, y=0.05in]
    \foreach \v in {50,100,150} {
      \draw[axis] (\v-50,0) -- ++(0,-2pt);
      \node[tick, anchor=north, yshift=-1pt] at (\v-50,0) {\v};
    }
    \draw[fullref] (0,54.8-40) -- (130,54.8-40);
    \FwSq{FwFull}{163.2-50,54.8-40}
    \FwTri{FwLow}{68.2-50,42.7-40}
    \FwDia{FwRule}{110.4-50,48.2-40}
    \FwInv{FwActor}{106.7-50,49.3-40}
    \FwCirc{FwBase}{127.4-50,54.6-40}
    \FwOursMark{108.4-50,55.4-40}
  \end{scope}

  \draw[black!65, line width=1.1pt, -{Latex[length=5pt,width=5pt]}] (0.165,0.92) -- (0.165,1.57);
  \node[rotate=90, inner sep=0pt] at (0.055,1.245) {Success rate (\%)};
  \draw[black!65, line width=1.1pt, -{Latex[length=5pt,width=5pt]}] (2.10,0.43) -- (1.45,0.43);
  \node[inner sep=0pt] at (1.775,0.32) {Tokens per task (k)};

  \FwSq{FwFull}{0.22,0.17}      \node[anchor=west, inner sep=0pt] at (0.29,0.17) {Full screenshot};
  \FwTri{FwLow}{1.30,0.17}      \node[anchor=west, inner sep=0pt] at (1.37,0.17) {Low-res};
  \FwDia{FwRule}{2.25,0.17}     \node[anchor=west, inner sep=0pt] at (2.32,0.17) {Rule ROI};
  \FwInv{FwActor}{0.22,0.03}    \node[anchor=west, inner sep=0pt] at (0.29,0.03) {GUI-Actor ROI};
  \FwCirc{FwBase}{1.30,0.03}    \node[anchor=west, inner sep=0pt] at (1.37,0.03) {Base-model ROI};
  \FwOursMark{2.25,0.03}        \node[anchor=west, inner sep=0pt, font=\fontsize{7}{8.4}\selectfont\bfseries] at (2.32,0.03) {Ours};
\end{tikzpicture}\ignorespaces}
\caption{\textbf{Success rate against tokens per task in two agent frameworks.} GPT-6 Luna on OSWorld-Verified. Each dashed line marks the success rate of Full screenshot in that framework. The panels share the success-rate scale and use separate token scales. The arrows indicate the preferred directions for success rate and token use.}
\label{fig:frameworks}
\end{figure}

To test whether \sys depends on Agent S3, we also run it in the agent loop of UI-TARS~\cite{uitars}, with GPT-6 Luna as the model (Figure~\ref{fig:frameworks}). This loop makes one call per step, and this call does both reflection and action selection. \sys therefore selects one ROI for each job (Section~\ref{sec:method:builder}). \sys reaches a success rate of 55.4\%, against 54.8\% for Full screenshot, and uses 34\% fewer tokens. Low-res, Rule ROI, and GUI-Actor ROI are 5.5 to 12.1 points below Full screenshot. Base-model ROI also stays close to Full screenshot (54.6\%), but it saves fewer tokens (22\%). In this loop, \sys takes more steps than Full screenshot, 14.7 against 11.8 per task.

\subsection{Cost Across Model Prices}
\label{sec:experiments:cost}

\sys reduces estimated task cost across the four main models in Table~\ref{tab:cost-models}, from GPT-6 Luna and Claude Haiku 5.5 to the more capable GPT-6 Sol and Astra. Across these models, it reduces the mean cost per task by 31--51\% relative to Full screenshot, including the cost of the selector. We compare costs on the same 118 OSWorld-Verified tasks solved by every configuration, so each comparison measures the cost of completing the same work. On the full evaluation set, the cost falls by 27--47\%, 39\% on average (Appendix~\ref{app:extensions}, Table~\ref{tab:cost-models-full}).

\begin{table}[!htbp]
\centering
\caption{\textbf{Cost across model prices on common successes.} We report mean tokens and cost per task on the 118 OSWorld-Verified tasks solved by every configuration in this comparison. Main covers reflection and action selection. Selector tokens include the input and output of local ROI selection. A dash indicates that the method uses no selector. Token totals include Main, Grounding, and Selector before rounding. Cost totals include Main, Grounding, and Selector. The selector runs locally, so we price its tokens at the rate of a hosted model of the same size, Gemma-3-4B~\cite{gemma3,openrouter-gemma3-4b-pricing} (\$0.05 per million input tokens and \$0.10 per million output tokens). API costs use standard provider rates~\cite{openai-gpt6-api-pricing,anthropic-haiku55-api-pricing}, with cache discounts applied to recorded cache hits. Small numbers show changes relative to Full screenshot for the same model, in percent. Green indicates an improvement and red a decline.}
\label{tab:cost-models}
\small
\setlength{\tabcolsep}{2pt}
\newcommand{\costresult}[2]{#1\makebox[2.2em][l]{#2}}
\resizebox{\linewidth}{!}{\begin{tabular}{lrrrrrrrr}
\toprule
 & \multicolumn{4}{c}{Tokens (k)$\downarrow$} & \multicolumn{4}{c}{Cost (\$)$\downarrow$} \\
\cmidrule(lr){2-5}\cmidrule(lr){6-9}
Method & \makebox[0pt][r]{Main}\hspace{2.2em} & \makebox[0pt][r]{Grounding}\hspace{1.3em} & \makebox[0pt][r]{Selector}\hspace{0.8em} & \makebox[0pt][r]{Total}\hspace{2.2em} & \makebox[0pt][r]{Main}\hspace{2.2em} & \makebox[0pt][r]{Grounding}\hspace{2.2em} & \makebox[0pt][r]{Selector}\hspace{0.8em} & \makebox[0pt][r]{Total}\hspace{2.2em} \\
\midrule
\multicolumn{9}{l}{\textit{GPT-6 Astra}} \\
\hspace{0.6em}\refval{Full screenshot (ref.)} & \costresult{\refval{136.0}}{} & \costresult{\refval{10.0}}{} & \refval{--}\makebox[0.8em][l]{} & \costresult{\refval{146.0}}{} & \costresult{\refval{1.07795}}{} & \costresult{\refval{0.00105}}{} & \refval{--}\makebox[0.8em][l]{} & \costresult{\refval{1.07901}}{} \\
\hspace{0.6em}Low-res & \costresult{58.1}{\better{$-$57\%}} & \costresult{10.2}{\worse{$+$2\%}} & --\makebox[0.8em][l]{} & \costresult{68.4}{\better{$-$53\%}} & \costresult{0.42380}{\better{$-$61\%}} & \costresult{0.00108}{\worse{$+$3\%}} & --\makebox[0.8em][l]{} & \costresult{0.42489}{\better{$-$61\%}} \\
\rowcolor{oursbg}\hspace{0.6em}\textbf{Ours} & \costresult{70.0}{\better{$-$49\%}} & \costresult{9.5}{\better{$-$5\%}} & 10.1\makebox[0.8em][l]{} & \costresult{89.6}{\better{$-$39\%}} & \costresult{0.52181}{\better{$-$52\%}} & \costresult{0.00101}{\better{$-$4\%}} & 0.00053\makebox[0.8em][l]{} & \costresult{0.52335}{\better{$-$51\%}} \\
\midrule
\multicolumn{9}{l}{\textit{GPT-6 Sol}} \\
\hspace{0.6em}\refval{Full screenshot (ref.)} & \costresult{\refval{168.3}}{} & \costresult{\refval{13.4}}{} & \refval{--}\makebox[0.8em][l]{} & \costresult{\refval{181.7}}{} & \costresult{\refval{0.27397}}{} & \costresult{\refval{0.00142}}{} & \refval{--}\makebox[0.8em][l]{} & \costresult{\refval{0.27539}}{} \\
\hspace{0.6em}Low-res & \costresult{74.5}{\better{$-$56\%}} & \costresult{15.1}{\worse{$+$13\%}} & --\makebox[0.8em][l]{} & \costresult{89.6}{\better{$-$51\%}} & \costresult{0.11995}{\better{$-$56\%}} & \costresult{0.00160}{\worse{$+$13\%}} & --\makebox[0.8em][l]{} & \costresult{0.12155}{\better{$-$56\%}} \\
\rowcolor{oursbg}\hspace{0.6em}\textbf{Ours} & \costresult{93.0}{\better{$-$45\%}} & \costresult{13.4}{\,\textcolor{refgray}{\scriptsize 0\%}} & 13.3\makebox[0.8em][l]{} & \costresult{119.8}{\better{$-$34\%}} & \costresult{0.15599}{\better{$-$43\%}} & \costresult{0.00142}{\,\textcolor{refgray}{\scriptsize 0\%}} & 0.00069\makebox[0.8em][l]{} & \costresult{0.15810}{\better{$-$43\%}} \\
\midrule
\multicolumn{9}{l}{\textit{GPT-6 Luna}} \\
\hspace{0.6em}\refval{Full screenshot (ref.)} & \costresult{\refval{156.9}}{} & \costresult{\refval{14.1}}{} & \refval{--}\makebox[0.8em][l]{} & \costresult{\refval{171.0}}{} & \costresult{\refval{0.01354}}{} & \costresult{\refval{0.00148}}{} & \refval{--}\makebox[0.8em][l]{} & \costresult{\refval{0.01502}}{} \\
\hspace{0.6em}Low-res & \costresult{75.9}{\better{$-$52\%}} & \costresult{15.8}{\worse{$+$12\%}} & --\makebox[0.8em][l]{} & \costresult{91.8}{\better{$-$46\%}} & \costresult{0.00683}{\better{$-$50\%}} & \costresult{0.00168}{\worse{$+$14\%}} & --\makebox[0.8em][l]{} & \costresult{0.00851}{\better{$-$43\%}} \\
\rowcolor{oursbg}\hspace{0.6em}\textbf{Ours} & \costresult{95.7}{\better{$-$39\%}} & \costresult{14.9}{\worse{$+$6\%}} & 13.7\makebox[0.8em][l]{} & \costresult{124.3}{\better{$-$27\%}} & \costresult{0.00811}{\better{$-$40\%}} & \costresult{0.00157}{\worse{$+$6\%}} & 0.00071\makebox[0.8em][l]{} & \costresult{0.01039}{\better{$-$31\%}} \\
\midrule
\multicolumn{9}{l}{\textit{Claude Haiku 5.5}} \\
\hspace{0.6em}\refval{Full screenshot (ref.)} & \costresult{\refval{219.4}}{} & \costresult{\refval{15.2}}{} & \refval{--}\makebox[0.8em][l]{} & \costresult{\refval{234.6}}{} & \costresult{\refval{0.02426}}{} & \costresult{\refval{0.00160}}{} & \refval{--}\makebox[0.8em][l]{} & \costresult{\refval{0.02586}}{} \\
\hspace{0.6em}Low-res & \costresult{110.0}{\better{$-$50\%}} & \costresult{15.3}{\worse{$+$0.7\%}} & --\makebox[0.8em][l]{} & \costresult{125.4}{\better{$-$47\%}} & \costresult{0.01356}{\better{$-$44\%}} & \costresult{0.00162}{\worse{$+$1\%}} & --\makebox[0.8em][l]{} & \costresult{0.01517}{\better{$-$41\%}} \\
\rowcolor{oursbg}\hspace{0.6em}\textbf{Ours} & \costresult{129.2}{\better{$-$41\%}} & \costresult{15.1}{\better{$-$0.7\%}} & 13.8\makebox[0.8em][l]{} & \costresult{158.0}{\better{$-$33\%}} & \costresult{0.01531}{\better{$-$37\%}} & \costresult{0.00160}{\,\textcolor{refgray}{\scriptsize 0\%}} & 0.00071\makebox[0.8em][l]{} & \costresult{0.01761}{\better{$-$32\%}} \\
\bottomrule
\end{tabular}}
\end{table}

\sys saves tokens primarily by reducing the number of image tokens sent to the main model. On the common-success subset, input accounts for 97.4--99.4\% of the main model's tokens with Full screenshot, and images account for an estimated 74--85\% of those input tokens. By pairing a low-resolution view with high-resolution crops, \sys uses an estimated 40--43\% as many image tokens per action step as Full screenshot, while increasing the mean step count by at most 0.53 steps per task. Appendix~\ref{app:extensions} reports the token breakdown, action-step counts, and crop areas (Table~\ref{tab:app-cost-token-breakdown}).

Grounding costs about \$0.001--\$0.002 per task, a small expense relative to the main model, especially when reflection and action selection use a higher-priced model. With GPT-6 Luna fixed as the grounding model, grounding accounts for about 16\% of \sys's API cost with Luna as the main model and about 0.2\% with Astra. Many dedicated grounding models are also compact enough to run locally~\cite{guiactor,uitars}.

\sys runs its selector locally, so ROI selection incurs no API charge. We price the local selector's tokens at the rate of a hosted model of the same size, Gemma-3-4B~\cite{openrouter-gemma3-4b-pricing} (\$0.05 per million input tokens and \$0.10 per million output tokens). At this rate, the selector costs \$0.0005--\$0.0007 per task. This is 0.1\% of the cost per task with GPT-6 Astra and 6.8\% with GPT-6 Luna. On one NVIDIA RTX PRO 6000 GPU, a selector model inference takes a median of 1.3\,s, against about 9\,s for a main-model call.

\subsection{Ablation Study}
\label{sec:experiments:ablation}

\begin{figure}[!htbp]
\centering
\begin{tikzpicture}[x=\columnwidth, y=0.40cm, font=\scriptsize, every node/.style={inner sep=1.5pt}]
  \node[font=\scriptsize\bfseries] at (0.55,0.94) {SR change (pp)};
  \node[font=\scriptsize\bfseries] at (0.84,0.94) {Token change (\%)};
  \fill[oursbg] (0,-0.4) rectangle (1,0.4);
  \draw[black!20] (0,-4.5) -- (1,-4.5);
  \foreach \tick in {-6,-4,-2,0} {
    \pgfmathsetmacro{\tickx}{0.65+0.03*\tick}
    \draw[black!16] (\tickx,0.42) -- (\tickx,-6.5);
    \node[below,font=\scriptsize,text=black!65] at (\tickx,-6.5) {$\tick$};
  }
  \foreach \tick in {-15,0,+10} {
    \pgfmathsetmacro{\tickx}{0.85+0.0075*\tick}
    \draw[black!16] (\tickx,0.42) -- (\tickx,-6.5);
    \node[below,font=\scriptsize,text=black!65] at (\tickx,-6.5) {$\tick$};
  }
  \draw[black!62] (0.65,0.42) -- (0.65,-6.5);
  \draw[black!62] (0.85,0.42) -- (0.85,-6.5);
  \node[anchor=east,font=\scriptsize\bfseries] at (0.37,0) {Ours};
  \fill[linkblue] (0.65,0) circle[radius=1.5pt];
  \fill[linkblue] (0.85,0) circle[radius=1.5pt];
  \node[font=\scriptsize,text=black!65] at (0.92,0) {ref.};
  \foreach \method/\srdelta/\tokdelta [count=\idx from 1] in {
    {reflection reuses ROI}/-2.2/+0.1,
    {action selection reuses ROI}/-1.7/-2,
    {w/o low-resolution view}/-5.5/-15,
    {w/o agent history}/-2.0/+1,
    {Rule ROI}/-1.9/+9,
    {Random crop (control)}/-4.4/+0.4
  } {
    \pgfmathsetmacro{\srend}{0.65+0.03*\srdelta}
    \node[anchor=east] at (0.37,-\idx) {\method};
    \fill[linkblue!62] (0.65,{-\idx-0.25}) rectangle (\srend,{-\idx+0.25});
    \node[anchor=east,font=\scriptsize] at (\srend,-\idx) {$\srdelta$};
    \pgfmathsetmacro{\tokend}{0.85+0.0075*\tokdelta}
    \fill[linkblue!62] (0.85,{-\idx-0.25}) rectangle (\tokend,{-\idx+0.25});
    \ifdim\tokdelta pt<0pt
      \node[anchor=east] at (\tokend,-\idx) {$\tokdelta$};
    \else
      \node[anchor=west] at (\tokend,-\idx) {$\tokdelta$};
    \fi
  }
\end{tikzpicture}
\caption{\textbf{Ablation results relative to \sys.} The left panel shows changes in success rate in percentage points (pp). The right panel shows percentage changes in tokens per task, excluding grounding. Ours achieves 61.2\% task success and uses 173.3k tokens per task.}
\label{fig:ablation-bars}
\end{figure}
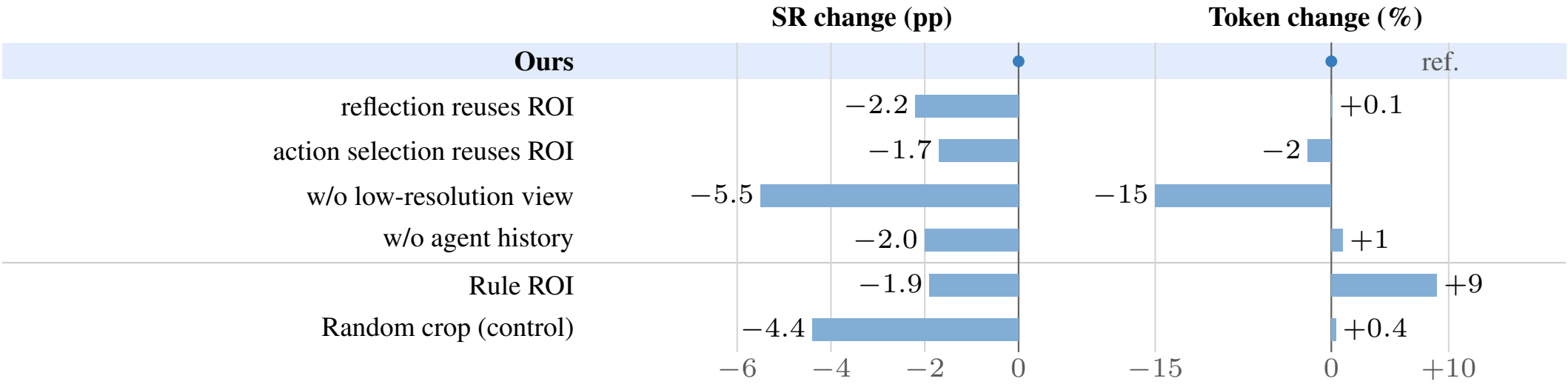

We evaluate the ablations with GPT-6 Luna on 361 OSWorld-Verified tasks. Figure~\ref{fig:ablation-bars} compares task success rate and token use across variants.

The low-resolution view preserves the layout of the whole screen and lets the agent see relevant elements outside the crop when the selector misses them. Omitting the view lowers the success rate from 61.2\% to 55.7\% while reducing token use by 15\%.

Reflection checks the outcome of the previous action, while action selection looks for details that guide the next action, so the two calls may need to look at different parts of the screen. Reusing the most recent ROI for reflection lowers the success rate by 2.2 percentage points. Reusing it for action selection lowers the success rate by 1.7 points. Both results favor selecting a fresh ROI for each call.

Previous actions help the selector infer what the agent has already done and what remains to be done. When the same screen can occur at different stages of a task, withholding that history can lead the selector to crop the wrong region, which may reduce task success. Withholding agent history lowers the success rate to 59.2\%, a drop of 2.0 percentage points.

To test whether crop location matters, we compare \sys with random cropping at a similar average crop size. Random crops cover 20\% of the screen, close to the 19.1\% mean crop area of \sys on the same tasks (Table~\ref{tab:main-results}). Yet random cropping achieves a success rate of 56.8\%, compared with 61.2\% for \sys. The gap suggests that where the agent looks matters even when crop areas are similar on average. Base-model ROI achieves a slightly lower success rate (56.1\%, Table~\ref{tab:main-results}) than random cropping, because its additional selection calls exhaust the per-task API request budget sooner.

\FloatBarrier

\section{Conclusion}
\label{sec:conclusion}

We presented \sys, an observation harness that reduces the cost of GUI agents without touching the model. \sys gives each model call a low-resolution view of the whole screen and one or more high-resolution crops of regions of interest (ROIs). A small learned selector reads the task and selects the ROI by the job of each call. Compared with full-resolution screenshots, \sys reduces tokens by 40\% and task cost by 39\% on average, while lowering the success rate by only 1.1 points.

\clearpage
\appendix

\setcounter{table}{0}
\setcounter{figure}{0}
\renewcommand{\thetable}{S\arabic{table}}
\renewcommand{\thefigure}{S\arabic{figure}}
\renewcommand{\theHtable}{appendix.\arabic{table}}
\renewcommand{\theHfigure}{appendix.\arabic{figure}}

\FloatBarrier
\section{Evaluation protocol}
\label{app:protocol}

We evaluate on 361 tasks from OSWorld-Verified and 250 tasks from WebArena-Verified. The OSWorld-Verified set excludes eight Google Drive tasks that require account setup. For WebArena-Verified v1.2.3, we consider tasks restricted to a single site and having exactly one start page. This yields 182 eligible tasks for Shopping Admin, 182 for Shopping, 106 for Reddit, 180 for GitLab, and 109 for Map. Within each site, we randomly sample 50 tasks without replacement. The resulting 250-task list is shared across all models and observation configurations. The complete task list is provided in Table~\ref{tab:webarena-task-list}.

\begin{table}[!htbp]
\centering
\caption{\textbf{The 250 WebArena-Verified v1.2.3 tasks used in our evaluation.} Each site contributes 50 tasks, listed in ascending order. The numbers are the official \texttt{task\_id} values in WebArena-Verified v1.2.3 for tasks belonging to the corresponding site. The same task list is used across all models and observation configurations.}
\label{tab:webarena-task-list}
\small
\setlength{\tabcolsep}{5pt}
\renewcommand{\arraystretch}{1.15}
\resizebox{\linewidth}{!}{\begin{tabular}{@{}lp{0.78\textwidth}@{}}
\toprule
Site & Task IDs \\
\midrule
Shopping Admin & \texttt{4}, \texttt{6}, \texttt{41}, \texttt{42}, \texttt{64}, \texttt{77}, \texttt{95}, \texttt{110}, \texttt{112}, \texttt{113}, \texttt{116}, \texttt{131}, \texttt{183}, \texttt{186}, \texttt{194}, \texttt{195}, \texttt{196}, \texttt{199}, \texttt{201}, \texttt{202}, \texttt{208}, \texttt{209}, \texttt{213}, \texttt{217}, \texttt{243}, \texttt{246}, \texttt{288}, \texttt{345}, \texttt{348}, \texttt{374}, \texttt{453}, \texttt{459}, \texttt{460}, \texttt{473}, \texttt{489}, \texttt{490}, \texttt{500}, \texttt{505}, \texttt{540}, \texttt{544}, \texttt{546}, \texttt{549}, \texttt{680}, \texttt{698}, \texttt{702}, \texttt{713}, \texttt{771}, \texttt{775}, \texttt{779}, \texttt{790} \\
\midrule
Shopping & \texttt{25}, \texttt{47}, \texttt{117}, \texttt{118}, \texttt{141}, \texttt{143}, \texttt{147}, \texttt{158}, \texttt{160}, \texttt{161}, \texttt{164}, \texttt{226}, \texttt{228}, \texttt{231}, \texttt{234}, \texttt{235}, \texttt{238}, \texttt{241}, \texttt{260}, \texttt{261}, \texttt{264}, \texttt{269}, \texttt{273}, \texttt{277}, \texttt{278}, \texttt{281}, \texttt{283}, \texttt{300}, \texttt{313}, \texttt{319}, \texttt{322}, \texttt{328}, \texttt{329}, \texttt{337}, \texttt{354}, \texttt{355}, \texttt{386}, \texttt{438}, \texttt{465}, \texttt{469}, \texttt{507}, \texttt{510}, \texttt{517}, \texttt{528}, \texttt{532}, \texttt{653}, \texttt{657}, \texttt{692}, \texttt{794}, \texttt{798} \\
\midrule
Reddit & \texttt{29}, \texttt{30}, \texttt{31}, \texttt{67}, \texttt{69}, \texttt{401}, \texttt{402}, \texttt{403}, \texttt{404}, \texttt{405}, \texttt{580}, \texttt{581}, \texttt{583}, \texttt{595}, \texttt{598}, \texttt{600}, \texttt{604}, \texttt{606}, \texttt{607}, \texttt{610}, \texttt{611}, \texttt{612}, \texttt{614}, \texttt{617}, \texttt{619}, \texttt{621}, \texttt{623}, \texttt{624}, \texttt{629}, \texttt{630}, \texttt{632}, \texttt{633}, \texttt{635}, \texttt{636}, \texttt{638}, \texttt{641}, \texttt{646}, \texttt{714}, \texttt{716}, \texttt{717}, \texttt{721}, \texttt{723}, \texttt{725}, \texttt{726}, \texttt{728}, \texttt{729}, \texttt{731}, \texttt{732}, \texttt{734}, \texttt{735} \\
\midrule
GitLab & \texttt{103}, \texttt{105}, \texttt{136}, \texttt{156}, \texttt{171}, \texttt{173}, \texttt{177}, \texttt{181}, \texttt{205}, \texttt{206}, \texttt{259}, \texttt{307}, \texttt{309}, \texttt{312}, \texttt{316}, \texttt{317}, \texttt{318}, \texttt{341}, \texttt{343}, \texttt{349}, \texttt{389}, \texttt{390}, \texttt{394}, \texttt{398}, \texttt{411}, \texttt{414}, \texttt{416}, \texttt{422}, \texttt{443}, \texttt{444}, \texttt{447}, \texttt{475}, \texttt{476}, \texttt{484}, \texttt{525}, \texttt{526}, \texttt{570}, \texttt{590}, \texttt{593}, \texttt{660}, \texttt{662}, \texttt{665}, \texttt{670}, \texttt{745}, \texttt{751}, \texttt{786}, \texttt{799}, \texttt{803}, \texttt{807}, \texttt{811} \\
\midrule
Map & \texttt{9}, \texttt{10}, \texttt{18}, \texttt{20}, \texttt{32}, \texttt{34}, \texttt{36}, \texttt{37}, \texttt{38}, \texttt{39}, \texttt{55}, \texttt{56}, \texttt{58}, \texttt{59}, \texttt{60}, \texttt{71}, \texttt{73}, \texttt{80}, \texttt{82}, \texttt{83}, \texttt{86}, \texttt{88}, \texttt{90}, \texttt{93}, \texttt{101}, \texttt{139}, \texttt{154}, \texttt{219}, \texttt{220}, \texttt{222}, \texttt{223}, \texttt{236}, \texttt{248}, \texttt{251}, \texttt{254}, \texttt{363}, \texttt{365}, \texttt{369}, \texttt{370}, \texttt{373}, \texttt{377}, \texttt{381}, \texttt{382}, \texttt{383}, \texttt{758}, \texttt{761}, \texttt{762}, \texttt{763}, \texttt{764}, \texttt{767} \\
\bottomrule
\end{tabular}}
\end{table}

Our main comparisons use Agent S3~\cite{agents3} with GPT-6 Luna or Claude Haiku 5.5 for reflection and action selection, using medium reasoning effort. GPT-6 Luna performs grounding with medium reasoning effort and receives the full-resolution screenshot in every observation configuration. The agent interacts through GUI actions, with Python and Bash execution disabled. OSWorld tasks run in desktop virtual machines, and WebArena tasks run in the benchmark's browser environment. For both benchmarks, the full-resolution screenshot is 1920$\times$1080, and the low-resolution view is 640$\times$360. ROI crops retain their original pixel resolution. The first action-selection call receives the full-resolution screenshot without ROI selection; subsequent calls receive the observation specified by the configuration. The learned selector is Qwen3-VL-4B, with training and output validation described in Appendix~\ref{app:method}.

A task attempt ends when the agent returns \texttt{DONE} or \texttt{FAIL}, exhausts its execution budget, or encounters an error that prevents further execution or evaluation. The benchmark's official evaluator determines task success. We retry each API call up to three times after an error or timeout. If all retries fail, or a VM or evaluation error cannot be recovered within the attempt, we restart the task under the same configuration. We repeat this process until an attempt yields a valid evaluation result. Attempts that exhaust the execution budget are evaluated and retained, without a rerun for that reason.

For each task in each run, we retain the score, steps, and token usage from the first attempt that finishes without an error requiring a restart. All interrupted attempts are excluded, even if the evaluator reports success. For an API call that is retried within the retained attempt, we count tokens only from the final request. We compute each run's metrics over the same task set and report their arithmetic mean across the three runs.

\FloatBarrier
\section{Additional results}
\label{app:extensions}

\FloatBarrier
\subsection{Estimating screenshot costs}
\label{app:screenshot-cost}

We analyze 8,506 reflection and action-selection requests from GPT-6 Luna with full-resolution screenshots on OSWorld-Verified. Screenshots are provided at 1920$\times$1080 with high detail.

To estimate screenshot tokens, we fit reported input tokens by least squares using screenshot count, text length in characters (plus four per message to approximate message overhead), and call type. We split by task ID, using IDs with first hexadecimal digit 0 through b for fitting and c through f for validation. The fit assigns about 2,447 tokens per screenshot. Across the 1,671 held-out requests, the mean absolute error for total input tokens is 77 tokens per request. We estimate that screenshots account for 79.2\% of input tokens and 78.5\% of all input and output tokens. Both shares round to about 79\%, as reported in the main text.

For each request, we assign the remaining input tokens to text and message overhead in proportion to their character weights. We use the reported cache-hit count as the length of the cached prefix and allocate that prefix to screenshots and text in prompt order. Requests without a recorded cache count receive no discount in the estimate. We then apply the standard GPT-6 Luna API rates of \$0.10, \$0.01, and \$0.50 per million uncached input, cached input, and output tokens, respectively~\cite{openai-gpt6-api-pricing}. Dividing the estimated screenshot cost by the total cost of reflection and action selection yields 75.5\%.

\FloatBarrier
\subsection{Variation across runs}
\label{app:run-variation}

Table~\ref{tab:main-results-std} reports the standard deviations of task success rate and mean tokens per task across three runs for all configurations in Table~\ref{tab:main-results}. We compute each metric separately for each run over the same task set, then summarize its variation across runs. SR standard deviations are in percentage points, and token standard deviations are in thousands of tokens per task. Token accounting follows Table~\ref{tab:main-results}, excluding grounding and local ROI selection. Although success rates vary across runs, \sys achieves higher mean success rates than the other ROI methods across both benchmarks and both main models (Table~\ref{tab:main-results}), while substantially reducing token use relative to Full screenshot.

\begin{table}[!htbp]
\centering
\caption{\textbf{Standard deviations across three runs for the configurations in Table~\ref{tab:main-results}.} SR standard deviations are in percentage points. Token standard deviations are in thousands of tokens per task, using the same accounting as Table~\ref{tab:main-results}.}
\label{tab:main-results-std}
\small
\setlength{\tabcolsep}{5pt}
\resizebox{\linewidth}{!}{\begin{tabular}{lrrrrrrrr}
\toprule
 & \multicolumn{4}{c}{GPT-6 Luna} & \multicolumn{4}{c}{Claude Haiku 5.5} \\
\cmidrule(lr){2-5}\cmidrule(lr){6-9}
 & \multicolumn{2}{c}{OSWorld-Verified} & \multicolumn{2}{c}{WebArena-Verified} & \multicolumn{2}{c}{OSWorld-Verified} & \multicolumn{2}{c}{WebArena-Verified} \\
\cmidrule(lr){2-3}\cmidrule(lr){4-5}\cmidrule(lr){6-7}\cmidrule(lr){8-9}
Method & SR (\%) & Tokens (k) & SR (\%) & Tokens (k) & SR (\%) & Tokens (k) & SR (\%) & Tokens (k) \\
\midrule
Full screenshot & 0.83 & 2.58 & 2.31 & 3.62 & 1.12 & 1.53 & 1.29 & 4.24 \\
Low-res & 2.08 & 2.14 & 1.41 & 4.28 & 2.26 & 1.96 & 1.60 & 2.11 \\
Rule ROI & 2.54 & 1.38 & 0.80 & 3.39 & 1.88 & 3.65 & 2.41 & 1.96 \\
GUI-Actor ROI & 1.28 & 1.36 & 1.62 & 1.02 & 0.89 & 1.39 & 1.51 & 4.18 \\
Base-model ROI & 2.08 & 2.83 & 1.41 & 1.32 & 1.11 & 3.63 & 0.61 & 1.43 \\
\rowcolor{oursbg}\textbf{Ours} & 2.27 & 1.74 & 1.15 & 2.28 & 0.64 & 2.38 & 1.74 & 3.53 \\
\bottomrule
\end{tabular}}
\end{table}

\FloatBarrier
\subsection{Additional comparisons}
\label{app:additional-comparisons}

Table~\ref{tab:cost-models-full} reports success rates, mean token use, and mean costs on the full OSWorld-Verified task set for GPT-6 Astra, Sol, Luna, and Claude Haiku 5.5.

\begin{table}[!htbp]
\centering
\caption{\textbf{Cost across model prices on the full OSWorld-Verified evaluation.} Success rates and mean tokens and costs per task are computed over all 361 tasks. For Luna and Haiku, success rates follow Table~\ref{tab:main-results}. Main covers reflection and action selection. All grounding calls use GPT-6 Luna. Selector tokens include the input and output of local ROI selection. A dash indicates that the method uses no selector. Token totals include Main, Grounding, and Selector before rounding. Cost totals include the API costs of Main and Grounding and the estimated Selector cost, using the same rates as Table~\ref{tab:cost-models}. API costs use standard provider rates~\cite{openai-gpt6-api-pricing,anthropic-haiku55-api-pricing}, with cache discounts applied to recorded cache hits. Small numbers show changes relative to Full screenshot for the same model, in percentage points for SR and percent otherwise. Green indicates an improvement and red a decline.}
\label{tab:cost-models-full}
\small
\setlength{\tabcolsep}{2pt}
\newcommand{\costresult}[2]{#1\makebox[2.2em][l]{#2}}
\resizebox{\linewidth}{!}{\begin{tabular}{lrrrrrrrrr}
\toprule
 & & \multicolumn{4}{c}{Tokens (k)$\downarrow$} & \multicolumn{4}{c}{Cost (\$)$\downarrow$} \\
\cmidrule(lr){3-6}\cmidrule(lr){7-10}
Method & \makebox[0pt][r]{SR (\%)$\uparrow$}\hspace{2.2em} & \makebox[0pt][r]{Main}\hspace{2.2em} & \makebox[0pt][r]{Grounding}\hspace{1.3em} & \makebox[0pt][r]{Selector}\hspace{0.8em} & \makebox[0pt][r]{Total}\hspace{2.2em} & \makebox[0pt][r]{Main}\hspace{2.2em} & \makebox[0pt][r]{Grounding}\hspace{2.2em} & \makebox[0pt][r]{Selector}\hspace{0.8em} & \makebox[0pt][r]{Total}\hspace{2.2em} \\
\midrule
\multicolumn{10}{l}{\textit{GPT-6 Astra}} \\
\hspace{0.6em}\refval{Full screenshot (ref.)} & \costresult{\refval{77.1}}{} & \costresult{\refval{278.9}}{} & \costresult{\refval{17.1}}{} & \refval{--}\makebox[0.8em][l]{} & \costresult{\refval{296.0}}{} & \costresult{\refval{2.48816}}{} & \costresult{\refval{0.00182}}{} & \refval{--}\makebox[0.8em][l]{} & \costresult{\refval{2.48998}}{} \\
\hspace{0.6em}Low-res & \costresult{72.8}{\worse{$-$4.3}} & \costresult{110.7}{\better{$-$60\%}} & \costresult{18.9}{\worse{$+$11\%}} & --\makebox[0.8em][l]{} & \costresult{129.6}{\better{$-$56\%}} & \costresult{0.94831}{\better{$-$62\%}} & \costresult{0.00201}{\worse{$+$10\%}} & --\makebox[0.8em][l]{} & \costresult{0.95032}{\better{$-$62\%}} \\
\rowcolor{oursbg}\hspace{0.6em}\textbf{Ours} & \costresult{74.5}{\worse{$-$2.6}} & \costresult{150.1}{\better{$-$46\%}} & \costresult{17.1}{\,\textcolor{refgray}{\scriptsize 0\%}} & 24.5\makebox[0.8em][l]{} & \costresult{191.7}{\better{$-$35\%}} & \costresult{1.32111}{\better{$-$47\%}} & \costresult{0.00182}{\,\textcolor{refgray}{\scriptsize 0\%}} & 0.00127\makebox[0.8em][l]{} & \costresult{1.32420}{\better{$-$47\%}} \\
\midrule
\multicolumn{10}{l}{\textit{GPT-6 Sol}} \\
\hspace{0.6em}\refval{Full screenshot (ref.)} & \costresult{\refval{72.0}}{} & \costresult{\refval{369.4}}{} & \costresult{\refval{26.2}}{} & \refval{--}\makebox[0.8em][l]{} & \costresult{\refval{395.6}}{} & \costresult{\refval{0.68281}}{} & \costresult{\refval{0.00279}}{} & \refval{--}\makebox[0.8em][l]{} & \costresult{\refval{0.68561}}{} \\
\hspace{0.6em}Low-res & \costresult{67.8}{\worse{$-$4.2}} & \costresult{153.9}{\better{$-$58\%}} & \costresult{27.5}{\worse{$+$5\%}} & --\makebox[0.8em][l]{} & \costresult{181.4}{\better{$-$54\%}} & \costresult{0.28995}{\better{$-$58\%}} & \costresult{0.00294}{\worse{$+$5\%}} & --\makebox[0.8em][l]{} & \costresult{0.29289}{\better{$-$57\%}} \\
\rowcolor{oursbg}\hspace{0.6em}\textbf{Ours} & \costresult{70.2}{\worse{$-$1.8}} & \costresult{203.0}{\better{$-$45\%}} & \costresult{25.8}{\better{$-$2\%}} & 33.0\makebox[0.8em][l]{} & \costresult{261.8}{\better{$-$34\%}} & \costresult{0.38455}{\better{$-$44\%}} & \costresult{0.00275}{\better{$-$1\%}} & 0.00170\makebox[0.8em][l]{} & \costresult{0.38900}{\better{$-$43\%}} \\
\midrule
\multicolumn{10}{l}{\textit{GPT-6 Luna}} \\
\hspace{0.6em}\refval{Full screenshot (ref.)} & \costresult{\refval{62.3}}{} & \costresult{\refval{318.1}}{} & \costresult{\refval{23.7}}{} & \refval{--}\makebox[0.8em][l]{} & \costresult{\refval{341.8}}{} & \costresult{\refval{0.02983}}{} & \costresult{\refval{0.00252}}{} & \refval{--}\makebox[0.8em][l]{} & \costresult{\refval{0.03234}}{} \\
\hspace{0.6em}Low-res & \costresult{51.9}{\worse{$-$10.4}} & \costresult{127.1}{\better{$-$60\%}} & \costresult{24.0}{\worse{$+$1\%}} & --\makebox[0.8em][l]{} & \costresult{151.0}{\better{$-$56\%}} & \costresult{0.01232}{\better{$-$59\%}} & \costresult{0.00255}{\worse{$+$1\%}} & --\makebox[0.8em][l]{} & \costresult{0.01487}{\better{$-$54\%}} \\
\rowcolor{oursbg}\hspace{0.6em}\textbf{Ours} & \costresult{61.2}{\worse{$-$1.1}} & \costresult{173.3}{\better{$-$46\%}} & \costresult{23.3}{\better{$-$2\%}} & 26.5\makebox[0.8em][l]{} & \costresult{223.1}{\better{$-$35\%}} & \costresult{0.01619}{\better{$-$46\%}} & \costresult{0.00248}{\better{$-$2\%}} & 0.00137\makebox[0.8em][l]{} & \costresult{0.02003}{\better{$-$38\%}} \\
\midrule
\multicolumn{10}{l}{\textit{Claude Haiku 5.5}} \\
\hspace{0.6em}\refval{Full screenshot (ref.)} & \costresult{\refval{69.3}}{} & \costresult{\refval{496.8}}{} & \costresult{\refval{26.8}}{} & \refval{--}\makebox[0.8em][l]{} & \costresult{\refval{523.6}}{} & \costresult{\refval{0.05520}}{} & \costresult{\refval{0.00284}}{} & \refval{--}\makebox[0.8em][l]{} & \costresult{\refval{0.05804}}{} \\
\hspace{0.6em}Low-res & \costresult{63.8}{\worse{$-$5.5}} & \costresult{273.4}{\better{$-$45\%}} & \costresult{27.6}{\worse{$+$3\%}} & --\makebox[0.8em][l]{} & \costresult{301.1}{\better{$-$42\%}} & \costresult{0.03372}{\better{$-$39\%}} & \costresult{0.00294}{\worse{$+$4\%}} & --\makebox[0.8em][l]{} & \costresult{0.03666}{\better{$-$37\%}} \\
\rowcolor{oursbg}\hspace{0.6em}\textbf{Ours} & \costresult{68.1}{\worse{$-$1.3}} & \costresult{317.8}{\better{$-$36\%}} & \costresult{26.9}{\worse{$+$0.4\%}} & 32.9\makebox[0.8em][l]{} & \costresult{377.6}{\better{$-$28\%}} & \costresult{0.03780}{\better{$-$32\%}} & \costresult{0.00286}{\worse{$+$0.7\%}} & 0.00170\makebox[0.8em][l]{} & \costresult{0.04236}{\better{$-$27\%}} \\
\bottomrule
\end{tabular}}
\end{table}

Mid-res uses a single 1072$\times$603 image of the whole screen, with no crops. Based on GPT-6 Luna's image tokenization, we estimate 776 visual tokens per screenshot for Mid-res, approximately matching the average of 767 for \sys\ with its low-resolution view and high-resolution crop. On the same 361 OSWorld-Verified tasks with GPT-6 Luna, Mid-res achieves a mean success rate of 57.7\% (208.33 successful tasks out of 361), takes 11.8 action steps per task, and uses 162.1k tokens per task.

\begin{figure}[!htbp]
\centering
\includegraphics[width=\textwidth]{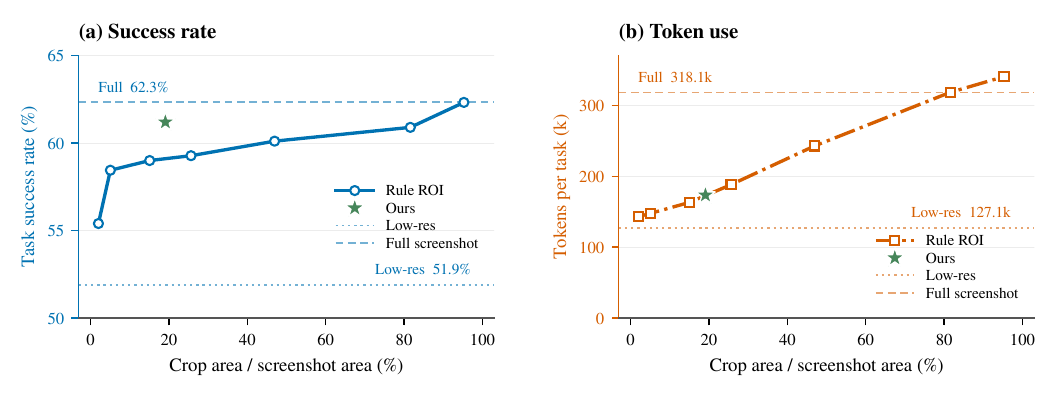}
\caption{\textbf{Effect of crop area on (a) success rate and (b) token use.} Blue circles show success rate, and orange squares show token use for Rule ROI. Stars mark \sys\ using the values in Table~\ref{tab:main-results}. GPT-6 Luna on 361 OSWorld-Verified tasks. Rule ROI points summarize the selected runs of the area sweep. The horizontal axis is the mean area of nonempty crops relative to the screenshot, excluding the low-resolution view and initial full screenshot. Tokens are means per task for reflection and action selection, excluding grounding. Horizontal reference lines show the values of Low-res and Full screenshot for each metric.}
\label{fig:rule-area-comparison}
\end{figure}

Figure~\ref{fig:rule-area-comparison} shows success rate and mean token use as the actual crop area varies. We include target areas of 2\%, 5\%, 15\%, 25\%, 45\%, 80\%, and 95\%. Larger crops yield diminishing success-rate gains as token use increases. At a similar crop area, \sys\ uses roughly as many tokens as the Rule ROI curve would suggest, but achieves a substantially higher success rate. Near-full-screen crops can use more tokens than Full screenshot because they are paired with a low-resolution view; per-task totals also depend on the number of steps.

Table~\ref{tab:app-matched-steps} compares action counts for GPT-6 Luna on tasks that all six methods solve.

\begin{table}[!htbp]
\centering
\caption{Action steps per task on the common-success subsets for GPT-6 Luna. Parentheses give the number of tasks.}
\label{tab:app-matched-steps}
\small
\setlength{\tabcolsep}{3.5pt}
\begin{tabular}{lrrrr}
\toprule
& \multicolumn{2}{c}{OSWorld (128)} & \multicolumn{2}{c}{WebArena (56)} \\
\cmidrule(lr){2-3}\cmidrule(lr){4-5}
Method & Mean & Median & Mean & Median \\
\midrule
Full screenshot & 7.03 & 6.0 & 6.52 & 6.0 \\
Low-res & 7.59 & 6.0 & 8.27 & 7.0 \\
Rule ROI & 7.25 & 6.0 & 7.20 & 6.0 \\
GUI-Actor ROI & 7.67 & 6.5 & 8.07 & 7.5 \\
Base-model ROI & 7.20 & 6.0 & 7.20 & 7.0 \\
\rowcolor{oursbg}\textbf{Ours} & 7.39 & 6.0 & 7.30 & 7.0 \\
\bottomrule
\end{tabular}
\end{table}

To examine where token savings come from, Table~\ref{tab:app-cost-token-breakdown} breaks down token use on the same 118 tasks and attempts as Table~\ref{tab:cost-models}. We take input and output token counts directly from recorded usage for reflection and action selection and estimate the image share from each logged request. For each model, we fit input tokens by least squares using call type, text length (plus four characters per message for overhead), the counts of full screenshots, low-resolution views, and crops, and the total number of $32\times32$ patches covering the crops, rounded up along each axis. The estimated image tokens are the sum of the image terms, counting each image each time it appears in a request. Text and message overhead are the remaining input tokens. In four-fold validation split by task ID, mean absolute error for total input tokens ranges from 28 to 117 tokens per request across models. Image tokens per step are estimated image tokens summed over requests divided by total action steps.

\begin{table}[!htbp]
\centering
\caption{\textbf{Observation and token breakdown on the 118 tasks in Table~\ref{tab:cost-models}.} Steps and tokens are means per task. Text and image tokens are estimates. Crop is the mean area of nonempty crops as a percentage of the original screenshot. Token counts exclude grounding and local selection.}
\label{tab:app-cost-token-breakdown}
\small
\setlength{\tabcolsep}{2.5pt}
\begin{tabular}{@{}lrrrrrr@{}}
\toprule
& & & \multicolumn{3}{c}{Input tokens (k)} & Output \\
\cmidrule(lr){4-6}
Method & Steps & Crop (\%) & Total & Text & Image & tokens (k) \\
\midrule
\multicolumn{7}{l}{\textit{GPT-6 Astra}} \\
Full screenshot & 6.67 & -- & 135.2 & 20.0 & 115.2 & 0.8 \\
Low-res & 6.94 & -- & 57.3 & 25.5 & 31.8 & 0.9 \\
Ours & 6.33 & 18.1 & 69.2 & 22.3 & 46.9 & 0.8 \\
\midrule
\multicolumn{7}{l}{\textit{GPT-6 Sol}} \\
Full screenshot & 7.77 & -- & 166.9 & 26.2 & 140.7 & 1.4 \\
Low-res & 8.43 & -- & 72.8 & 35.6 & 37.2 & 1.7 \\
Ours & 7.83 & 18.5 & 91.6 & 31.7 & 59.8 & 1.5 \\
\midrule
\multicolumn{7}{l}{\textit{GPT-6 Luna}} \\
Full screenshot & 7.34 & -- & 155.5 & 25.1 & 130.5 & 1.4 \\
Low-res & 8.18 & -- & 74.0 & 37.8 & 36.2 & 1.9 \\
Ours & 7.87 & 17.7 & 94.0 & 34.6 & 59.4 & 1.7 \\
\midrule
\multicolumn{7}{l}{\textit{Claude Haiku 5.5}} \\
Full screenshot & 7.86 & -- & 213.6 & 55.8 & 157.9 & 5.8 \\
Low-res & 7.89 & -- & 103.7 & 65.9 & 37.7 & 6.4 \\
Ours & 7.65 & 17.1 & 123.2 & 61.7 & 61.4 & 6.0 \\
\bottomrule
\end{tabular}
\end{table}

\FloatBarrier
\section{Case studies}
\label{app:failures}

\begin{figure}[!htbp]
\centering
\resizebox{0.95\textwidth}{!}{\input{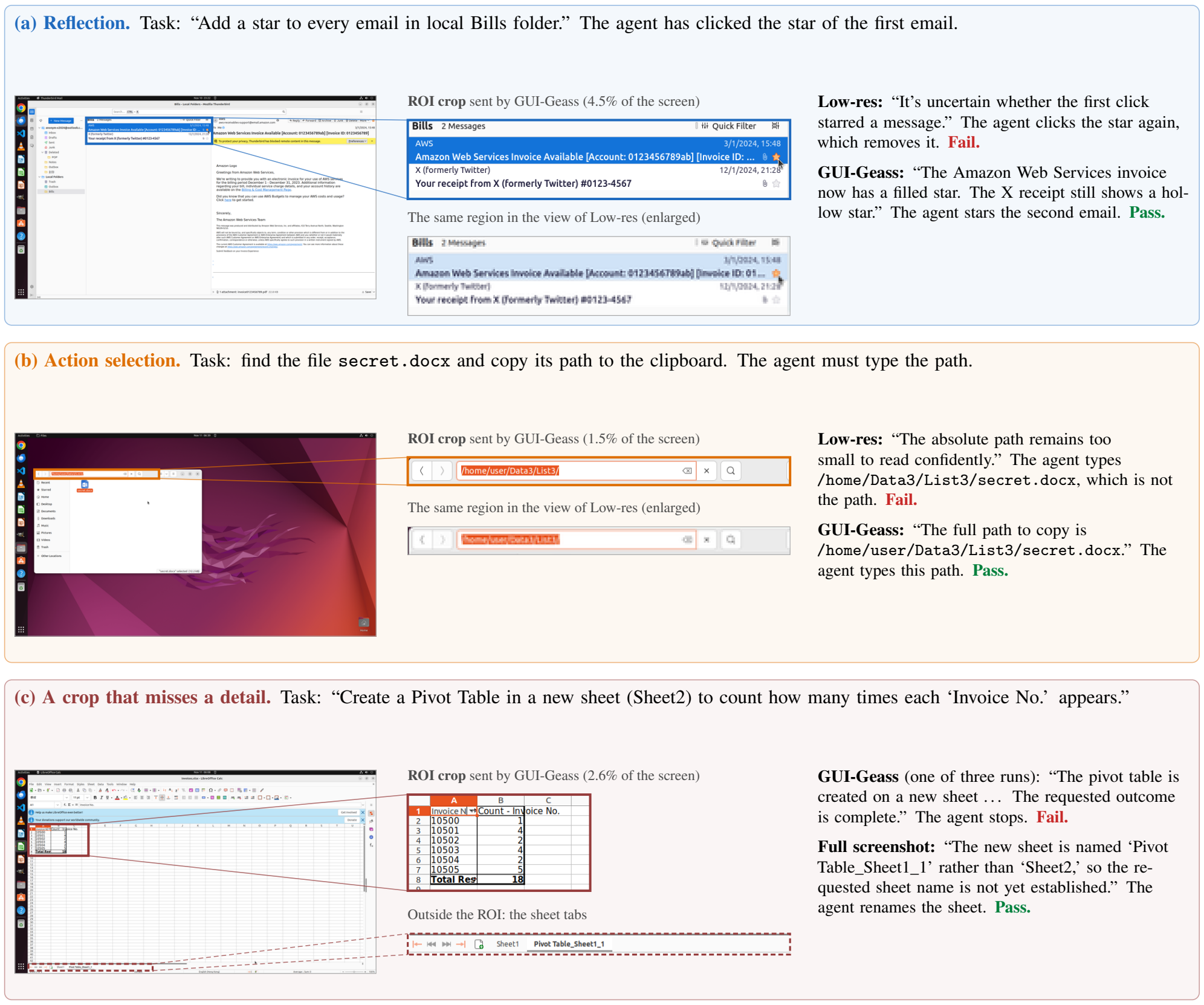}}
\caption{\textbf{Three steps from our runs with GPT-6 Luna on OSWorld-Verified.} Each row shows the view with the ROI that the learned selector chose, the crop that \sys sends, and what the agent wrote at this step. In (a) and (b), the crop shows a detail that the agent cannot read in the view of Low-res. In (c), the sheet tab lies outside the crop, and the agent stops too early. No box is marked by hand.}
\label{fig:cases}
\end{figure}

Figure~\ref{fig:cases} presents three examples from our GPT-6 Luna runs on OSWorld-Verified. They show how high-resolution crops provide details needed for reflection and action selection, and how missing a relevant detail can lead to premature termination. All ROIs were selected during the runs.

In the first example, the task is to add a star to every email in a folder (Figure~\ref{fig:cases}(a)). After clicking the first email's star, the agent must check whether it is filled. With Low-res, the agent cannot tell. It clicks the star again, which removes the star, and the task fails. With \sys, the reflection crop shows both emails at full resolution. The agent sees that the first star is filled and the second is not. It then stars the second email and passes the task.

The second example concerns copying a file's full path to the clipboard (Figure~\ref{fig:cases}(b)). To construct the path, the agent must read the folder path from the file manager's location bar and append the file name. With Low-res, the agent writes that the path is too small to read. It types a path that lacks one folder, and the task fails. With \sys, the action-selection crop shows the location bar in full resolution. In the illustrated run, the agent reads the full path correctly and completes the task.

The third example shows a limitation: the reflection crop includes the result of an operation but misses another detail required by the task (Figure~\ref{fig:cases}(c)). The agent must create a pivot table in a new sheet named Sheet2. It creates the table, but the sheet receives a default name, while the reflection crop covers only the table. The sheet tab with the name lies at the bottom of the screen, outside the ROI. In one of our three runs, the agent overlooks the incorrect sheet name in the low-resolution view. It reports that the task is done, and the task fails.

Across the same task set, 30 tasks fail in the Low-res runs but pass in the \sys runs. One task passes in the Low-res runs but fails in the \sys runs.

Cases like the one in Figure~\ref{fig:cases}(c) are rare. We find only two such failed attempts in our three runs.

\FloatBarrier
\section{Method details}
\label{app:method}

Algorithm~\ref{alg:select} gives the check that \sys applies to the output of the learned selector (Section~\ref{sec:method:selector}).

\begin{algorithm}[!htbp]
\caption{\textsc{Select} with the learned selector $f_\theta$. $\hat{I}_t$ is the copy of the screenshot that the selector reads. $\mathcal{B}_\alpha$ is the set of valid outputs: no box, or one box that covers at most a fraction $\alpha$ of the screen.}
\label{alg:select}
\algtext*{EndIf}
\begin{algorithmic}[1]
\Require screenshot $I_t$, task $g$, history $H_t$, job $j$, earlier outputs $c$
\State $b \gets f_\theta(\hat{I}_t, g, H_t, j, c)$
\If{$b \notin \mathcal{B}_\alpha$}
\State $b \gets f_\theta(\hat{I}_t, g, H_t, j, c, \text{reason})$ \Comment{one correction}
\EndIf
\If{$b \notin \mathcal{B}_\alpha$}
\State $b \gets \emptyset$ \Comment{send the view alone}
\EndIf
\State \Return $b$
\end{algorithmic}
\end{algorithm}

\sys crops only if the screen is large enough. On a small screen, the view and the crop together can have more pixels than the screenshot itself. The scale factor $z$ tells which case holds. The view has $1/z^2$ of the pixels of the screenshot, and a crop has at most a fraction $\alpha$ of them. So the two images never exceed the screenshot if $1/z^2 + \alpha \le 1$, that is, if $z \ge 1/\sqrt{1-\alpha}$. With $\alpha = 0.65$, this threshold is $z \ge 1.69$. If $z$ is below the threshold, \sys does not crop and sends the screenshot as it is. In our setting, a 1920$\times$1080 screen with a 640$\times$360 view has $z = 3$.

\FloatBarrier
\subsection{Training the learned selector}
\label{app:training}

We train the learned selector to output one ROI for each job of a step (Section~\ref{sec:method:training}). Public GUI data has no such ROIs, so we build the training data ourselves. First, we collect steps from human demonstrations. Second, we use GPT-6.1 Sol to label the ROI of each job at each step. Third, we widen these labels to avoid ROIs that are too small and miss details that the job needs. We then fine-tune the selector on the widened labels and evaluate it.

The demonstrations come from AgentNet~\cite{opencua}. We keep a task only if AgentNet marks it as completed and of good quality. To keep the test tasks out of the training data, we remove every task whose instruction is the same as one of the OSWorld and WebArena-Verified instructions or close to it in wording. A person then checks the closest remaining tasks and removes those that are too similar. We then select tasks across applications and take one step from each: a click near the middle of the task. After labeling, we have 1988 steps. We use 1891 of them for training and hold out the other 97, which the selector never sees in training.

We use GPT-6.1 Sol to label the two ROIs of each step, with one call for each job (Figure~\ref{fig:label-prompts}). Each call gets the task, the past actions, and the screenshot at full resolution. For reflection, the label is the smallest region that shows the outcome of the last action. If the screen does not show this outcome, the label has no ROI. For example, a copy command leaves no trace on the screen. For action selection, the label is the smallest region that holds the target of the next action and the content needed to identify it. For this label, the call also gets the recorded next action, which is the action that the person took next in the demonstration.

\begin{figure}[!htbp]
\centering
\fbox{\begin{minipage}{0.97\textwidth}\footnotesize
\textbf{Prompt 1: label for reflection.} You are the reflection labeler. Inspect only the visible current native screenshot and the immediately preceding action as represented in the past action codes. Assess only the visible result of that immediately preceding action, not every historical state; do not recommend, plan, or describe a next action. A failed preceding action is still valid evidence. Return one strict JSON object with exactly keys boxes, reflection, reason, observable. reflection must have exactly keys status, visible\_evidence, decision\_context; status is succeeded, failed, or uncertain. Each reflection text field and reason is at most 500 characters and contains no coordinates; reflection text must contain no coordinates and report only current visible evidence. No next-action advice. Coordinate values belong in boxes: boxes must be an empty list or a list with exactly one rectangle object with exactly numeric keys x1, y1, x2, y2, normalized xyxy coordinates in [0,1], positive area, and area at most 0.65 of the screen. Choose the smallest coherent UI region that preserves enough context to disambiguate the immediate outcome; do not tight-crop text or a point, and do not include unrelated panels. 0.65 is a maximum, not a target. If the outcome cannot be observed, use empty boxes and uncertain status. No markdown.\par\smallskip
\textbf{Prompt 2: label for action selection.} You are the current-operation region labeler. Choose the smallest coherent visible UI region that supports the task's current useful operation, including the target and necessary content or controls to disambiguate it. Do not merely crop the result of the immediately preceding action, tight-crop text or a point, or include unrelated panels. Use the current native screenshot, task, past action codes, generated reflection, and reference action as labeling evidence. The reference action may be wrong: if it conflicts with the task or visible screen, set trace\_issue true and choose a reasonable region supported by the screenshot rather than forcing the erroneous target. Return one strict JSON object with exactly keys boxes, reason, trace\_issue. boxes must be an empty list or a list with exactly one rectangle object with exactly numeric keys x1, y1, x2, y2, normalized xyxy coordinates in [0,1], positive area, and area at most 0.65 of the screen. 0.65 is a maximum, not a target. Use an empty list when no single useful region is localizable. reason is at most 500 characters. No markdown.\par\smallskip
\textbf{Prompt 3: review.} You independently review the candidate reflection and thinking labels using the current native screenshot, task, past action codes, and reference action. The reflection box must support only the visible result of the immediately preceding action, not all historical states; the thinking box must support the current useful operation and include only the necessary content/control context. The reference action may be wrong and must never be used to infer reflection text or reflection observability. If the reflection candidate says observable false, preserve its empty box and uncertain status unless the screenshot itself shows a localizable result of the immediately preceding action; in that case revise only the box. You may keep, revise, or reject each box independently. Correct boxes only: do not rewrite or replace candidate reflection text. Set reflection\_text\_safe true only if the text reports current visible evidence, has no coordinates, and gives no next-action advice. Return exactly one JSON object with keys reflection\_decision, reflection\_boxes, reflection\_reason, thinking\_decision, thinking\_boxes, thinking\_reason, reflection\_text\_safe. Decisions are keep, revise, or reject. Each box list must be an empty list or a list with exactly one rectangle object with exactly numeric keys x1, y1, x2, y2, normalized xyxy coordinates in [0,1], positive area, and area at most 0.65 of the screen. Choose the smallest coherent region that preserves enough context to disambiguate the relevant outcome or operation; do not tight-crop text/a point or include unrelated panels. 0.65 is a maximum, not a target. Each reason is at most 500 characters. No markdown.\par\smallskip
\textbf{Prompt 4: region for widening.} You are an independent visual-region selector. Follow the supplied user prompt and inspect only the accompanying current screenshot. Use the task, action history, and supplied generated reflection when present. Treat that reflection as context, not as an answer key. Do not use hidden labels or assume an unshown future action. Return one JSON object with required key boxes and optional key reason. boxes must be [] or a list containing exactly one rectangle with numeric keys x1, y1, x2, y2. Coordinates must be finite, normalized to [0,1], have positive width and height, and cover no more than 0.65 of the image area. If present, reason must be a brief visible-evidence summary of at most 240 characters, not chain-of-thought or a future action. The separate reason is diagnostic only; evaluation uses boxes. Add no other fields.
\end{minipage}}
\caption{\textbf{The four prompts that we give to GPT-6.1 Sol for labeling, word for word.} Prompts~1 and~2 produce the labels, and prompt~3 reviews them. Prompt~4 selects a region from the inputs of the selector alone, for widening. In the prompts, ``thinking'' stands for action selection, and ``reference action'' stands for the recorded next action, which is the action that the person took next in the demonstration.}
\label{fig:label-prompts}
\end{figure}

Every label prompt limits a box to 65\% of the screen. This is the limit $\alpha$ of Section~\ref{sec:method:selector}, so the labels and the selector follow the same rule. With this limit, the view and one crop together have at most 76\% of the pixels of the screenshot in our setting.

We check the labels in two ways. First, one more call of GPT-6.1 Sol reviews each label and keeps, revises, or rejects it. Second, a person checks 200 randomly chosen labels after widening (Section~\ref{sec:method:training}). A label counts as correct if its ROI covers the region that a person looks at for that job and contains the information that the job needs. By this rule, 193 of the 200 labels are correct.

We widen the training labels to reduce the risk of missing details at inference time. GPT-6.1 Sol labels with more information than the selector has at run time: the screenshot at full resolution and, for action selection, the recorded next action. Its labels are small, with a median of 3.5\% of the screen. A selector trained on these labels has the recorded next click inside its ROI in only 61 of the 97 held-out steps. To avoid such misses, we widen each training label. GPT-6.1 Sol (prompt~4 in Figure~\ref{fig:label-prompts}) and an earlier version of the selector each select a region without the recorded next action. The widened label is the smallest box that covers the label and these regions. The median grows to 12.5\% of the screen. With the widened labels, the selector has the click inside its ROI in 82 of the 97 steps (Table~\ref{tab:app-selector-heldout}).

We also add training examples that help the selector handle failed actions and task completion. These comprise 47 labeled steps from the training tasks. Most of them show a state after something went wrong, such as an unexpected dialog or a file that is not saved. The rest show a normal state or the last screen of a task. GPT-6.1 Sol labels their ROIs, and in a second pass GPT-6.1 Sol checks each label against the screenshot. In total, the training set has 3876 examples, one for each job of each step.

We fine-tune Qwen3-VL-4B~\cite{qwen3vl}. We choose a small open model because the selector runs before each model call, so each selection must be cheap. Its pre-training also covers GUI data and grounding with bounding boxes~\cite{qwen3vl}, the two things that the selector needs. We train LoRA adapters~\cite{lora} on its language model and keep all other weights frozen, including the vision encoder. The adapters target the query, key, value, and output projections, with rank 16, scaling factor 32, and dropout 0.05. We train on one NVIDIA RTX PRO 6000 Blackwell GPU with 96 GB of memory, using BF16 precision. We use AdamW with weight decay 0.01 and an effective batch size of four, obtained with a microbatch size of one and four gradient accumulation steps. The initial training stage uses a maximum sequence length of 3,072 tokens. We train in four stages, in the order above: first on the labels, then on the widened labels, and then with the failure cases, in two parts. The stages run for 10, 8, 2, and 3 epochs, at learning rates of $10^{-4}$, $3\times10^{-5}$, $10^{-5}$, and $10^{-5}$. Each stage starts from the weights of the stage before.

At inference time, the selector receives the current screenshot, the task instruction, and recent history. For reflection, it selects a region that shows the result of the last action. For action selection, it also receives the current reflection and selects a region that supports the next operation. The output is a JSON object containing one normalized bounding box or an empty list.

We evaluate the selector on the 97 held-out steps, against their labels, which we do not widen (Table~\ref{tab:app-selector-heldout}). For action selection, the recorded next click is inside the ROI in 82 of the 97 steps. For reflection, the ROI covers 89\% of the label on average. We also use these steps to choose the selector, so these numbers can be higher than on new data.

\begin{table}[!htbp]
\centering
\caption{The learned selector on the 97 held-out steps. Click inside counts the steps where the recorded next click lies inside the ROI. It applies only to action selection, because reflection looks back at the last action. Area is the mean area of the ROI as a share of the screen.}
\label{tab:app-selector-heldout}
\small
\setlength{\tabcolsep}{5pt}
\begin{tabular}{lrr}
\toprule
Job & Click inside & Area \tabularnewline
\midrule
Reflection & -- & 17.3\% \tabularnewline
Action selection & 82/97 & 16.5\% \tabularnewline
\bottomrule
\end{tabular}
\end{table}

\FloatBarrier
\subsection{Rule-based selector}
\label{app:rule-selector}

The rule-based selector uses screenshot changes without task instructions or model-generated hints. It compares consecutive screenshots at 640$\times$360 resolution and divides the difference map into 8$\times$8-pixel tiles. A pixel is marked as changed when its mean absolute RGB difference is at least 18; a tile is marked when at least 5\% of its pixels change. Connected changed tiles form candidate regions, with small components removed and nearby regions merged. The selector updates the previous crop with related changes or uses a detected region to initialize it. If neither is available, it places the crop at the screen center. It then adjusts the crop toward a preset fraction of the screen area, set to 25\% for the mid setting in our main experiments. This is a soft target: the crop may expand to include an overlapping changed region when the additional coverage outweighs the increase in area. Without new changes, it retains the previous crop location. Each observation contains one crop at the original resolution and a low-resolution view, and reflection and action selection share this observation.

\end{document}